\documentclass{article}
\pdfoutput=1
\PassOptionsToPackage{numbers,compress}{natbib}
\PassOptionsToPackage{table,dvipsnames}{xcolor}
\usepackage[main, final]{neurips_2026}

\usepackage[utf8]{inputenc}
\usepackage[T1]{fontenc}
\usepackage{hyperref}
\usepackage{url}
\usepackage{booktabs}
\usepackage{tabularx}
\usepackage{amsmath,amsthm,amssymb,amsfonts,array}
\usepackage{microtype}
\usepackage{xcolor}
\usepackage{algorithm}
\usepackage{algpseudocode}
\usepackage{graphicx}
\usepackage{subcaption}
\usepackage{multirow}
 
\newcommand{\paperfigure}[2][]{%
  \IfFileExists{#2}{\includegraphics[#1]{#2}}{%
    \fbox{\parbox[c][0.6\linewidth][c]{0.85\linewidth}{%
      \centering\scriptsize Original image retained in project\\[3pt]
      \nolinkurl{#2}\\[3pt]External image unavailable in this preview}}%
  }%
}

\definecolor{bestcell}{RGB}{255,235,235}
\definecolor{secondcell}{RGB}{235,245,255}

\theoremstyle{plain}
\newtheorem{theorem}{Theorem}[section]
\newtheorem{proposition}[theorem]{Proposition}
\newtheorem{lemma}[theorem]{Lemma}

\theoremstyle{definition}

\theoremstyle{remark}

\newcommand{\R}{\mathbb{R}}
\newcommand{\E}{\mathbb{E}}

\newcommand{\dd}{\mathrm d}
\newcommand{\Id}{\mathbf{I}}
\newcommand{\vect}[1]{\mathbf{#1}}
\newcommand{\mat}[1]{\mathbf{#1}}
\newcommand{\zero}{\mathbf{0}}
\newcommand{\Cov}{\operatorname{Cov}}
\newcommand{\Sym}{\operatorname{sym}}
\newcommand{\Var}{\operatorname{Var}}

\hypersetup{pdftitle={Inference-Time Self-Aligned Drift for Few-Step Flow Matching},
pdfauthor={Shigui Li, Jian Xu, Wei Chen, Junmei Yang, Fei Wang, Daiguo Zhou, Delu Zeng}}
\title{Inference-Time Self-Aligned Drift for Few-Step Flow Matching}

\author{\normalfont\mdseries
  \textbf{Shigui Li}\textsuperscript{1,\,2*}
  \quad
  \textbf{Jian Xu}\textsuperscript{3}
  \quad
  \textbf{Wei Chen}\textsuperscript{1}
  \quad
  \textbf{Junmei Yang}\textsuperscript{1}
  \\
  \textbf{Fei Wang}\textsuperscript{2}
  \quad
  \textbf{Daiguo Zhou}\textsuperscript{2}
  \quad
  \textbf{Delu Zeng}\textsuperscript{1\ensuremath{\dagger}}
  \\
  \textsuperscript{1}South China University of Technology
  \quad
  \textsuperscript{2}MiLM Plus, Xiaomi Inc.
  \quad
  \textsuperscript{3}AIP, RIKEN
}

\begin{document}
\maketitle

\begingroup
\renewcommand{\thefootnote}{\fnsymbol{footnote}}
\footnotetext[1]{Work done during an internship at Xiaomi Inc. Email: sgl.shiguili@gmail.com.}
\footnotetext[2]{Corresponding author: Delu Zeng (dlzeng@scut.edu.cn).}
\endgroup

\begin{abstract}
Flow Matching (FM) provides an efficient formulation for
continuous-time generative modeling through deterministic transport. However, coarse ordinary differential equation (ODE) inference can suppress variation in the generated distribution when sampling is reduced to only a few steps. Stochastic differential equation (SDE) sampling offers a source of random fluctuations, but simply adding isotropic noise to a coarse update cannot generally restore the lost covariance. To improve few-step generation, we propose Self-Aligned Drift (SADrift), an inference-time framework that combines a velocity-history drift correction with local stochastic refinement. Specifically, SADrift forms the drift from the difference between the current velocity and a moving average of past predictions. It then
integrates this drift with Gaussian fluctuations through an exact local Ornstein--Uhlenbeck transition, calibrating the noise scale from the model's response to previous sampling perturbations.  For linear FM, we quantify the covariance omitted by a population Euler step and relate it to velocity changes along the flow. By accounting for stochastic history and calibration bias, we derive conditions for reducing the leading local covariance error. The refinement requires no retraining, external guidance models, or additional neural function evaluations (NFE). On ImageNet-256 with SiT-XL/2, SADrift cuts 10-NFE Euler FID from 8.35
to 3.82 and reaches 2.00 with 20-step Heun2 (vs.\ 2.06 at 250 steps). It also improves VBench temporal consistency scores on few-step video generation with a distilled Wan2.1 pipeline. 
\end{abstract}

\section{Introduction}
\label{sec:intro}

Flow matching (FM) learns a velocity field that transports noise into
data \citep{lipman2023flow,liu2023flow}, providing an efficient framework
for continuous-time generative modeling. Together with diffusion
models, it underlies modern image and video generators
\citep{ho2020denoising,song2021score,ma2024sit}. In linear FM, training
uses straight paths between paired noise and data samples, while
generation follows the learned field through an ordinary differential
equation (ODE). Reducing the number of neural function evaluations
(NFE) accelerates generation, but each step must then approximate the
transport over a longer interval. This coarse approximation can
suppress variation present in the continuous-time flow.

In linear FM, the population velocity exactly transports the
target marginals in continuous time. A finite Euler step, however,
returns the conditional mean of the next state on the paired
interpolation, omitting variation around that mean. For an input drawn
from the FM marginal, the law of total covariance gives the exact
covariance deficit. Independent source--target pairing provides an
extreme example: a single population Euler step from noise to data maps
every initial sample to the data mean. We refer to this finite-step
averaging effect as \emph{conditional-mean concentration}.
Since the missing covariance need not be isotropic, adding independent
isotropic noise cannot generally restore it.

Existing approaches improve few-step generation through changes to
training or sampling. Distillation and consistency training learn
predictors for short trajectories
\citep{salimans2022progressive,song2023consistency,liu2024instaflow},
while path design modifies the transport learned during training
\citep{albergo2023building,lee2023minimizing,tong2024improving}.
For pretrained models, high-order solvers improve integration accuracy
by combining velocity or score predictions
\citep{lu2022dpm,lu2025dpm,zhao2023unipc}.
Stochastic refinement is provided by predictor--corrector methods
\citep{song2021score} and restart sampling, which alternates noise
injection with backward ODE integration \citep{xu2023restart}.
Previous evaluations can also supply information for subsequent
updates: adaptive momentum samplers reuse past predictions to
stabilize or accelerate diffusion sampling
\citep{wang2023boosting,wen2024score}, while Free Hunch estimates
denoiser covariance without additional model evaluations 
\citep{rissanen2025freehunch}. We investigate how velocity history
and the model's response to previous sampling perturbations can
jointly guide a few-step FM update.

\begin{figure*}[t]
    \vspace{-0.3cm}
    \centering
    \captionsetup[subfigure]{labelformat=empty, skip=2pt}

    \rotatebox{90}{\makebox[7em]{\footnotesize Base}}
    \begin{subfigure}{0.23\linewidth}
        \centering
        \paperfigure[width=\linewidth]{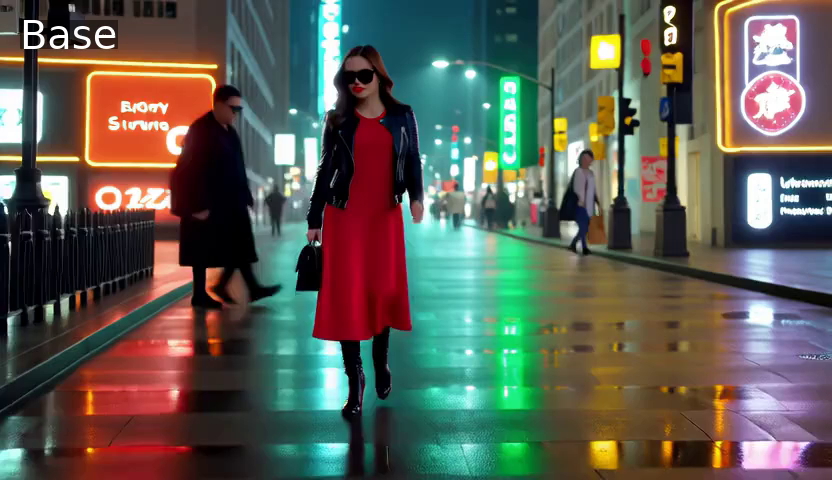}
    \end{subfigure} \hfill
    \begin{subfigure}{0.23\linewidth}
        \centering
        \paperfigure[width=\linewidth]{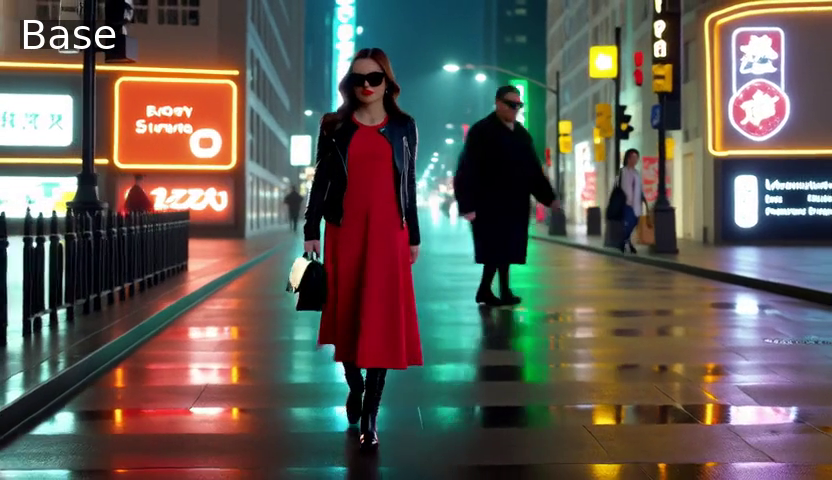}
    \end{subfigure} \hfill
    \begin{subfigure}{0.23\linewidth}
        \centering
        \paperfigure[width=\linewidth]{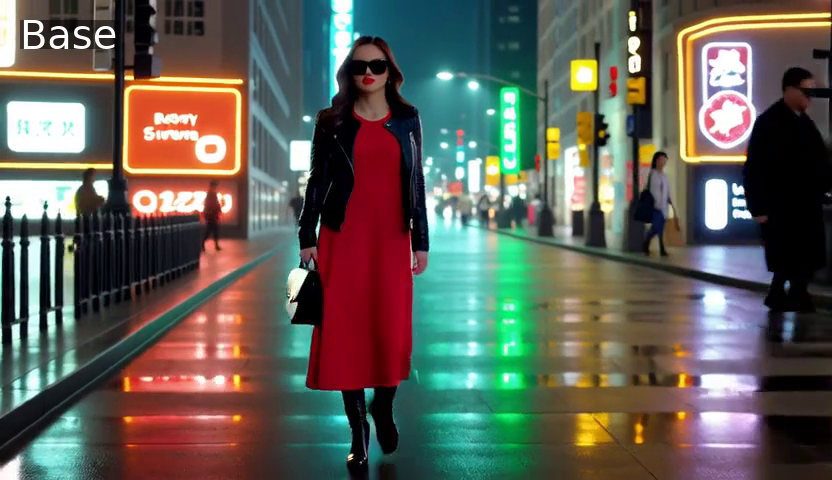}
    \end{subfigure} \hfill
    \begin{subfigure}{0.23\linewidth}
        \centering
        \paperfigure[width=\linewidth]{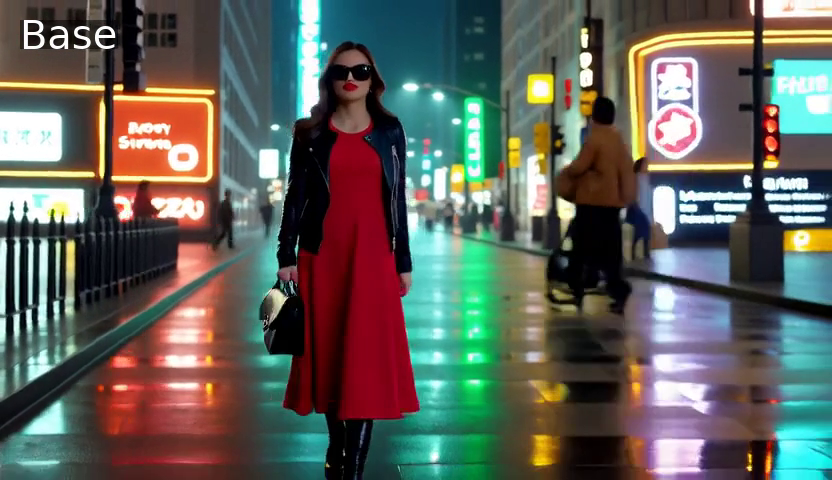}
    \end{subfigure}

    \vspace{2pt}

    \rotatebox{90}{\makebox[7em]{\footnotesize \textbf{Ours}}}
    \begin{subfigure}{0.23\linewidth}
        \centering
        \paperfigure[width=\linewidth]{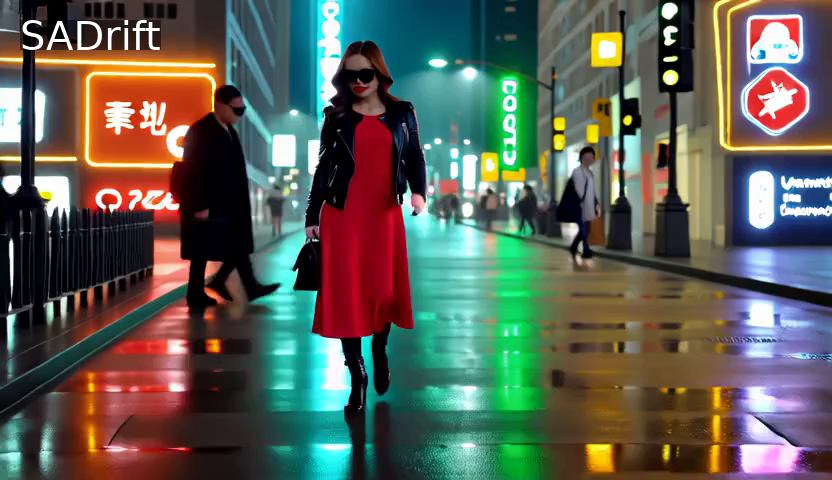}
        \caption{\footnotesize $t=0.0\,\mathrm{s}$}
    \end{subfigure} \hfill
    \begin{subfigure}{0.23\linewidth}
        \centering
        \paperfigure[width=\linewidth]{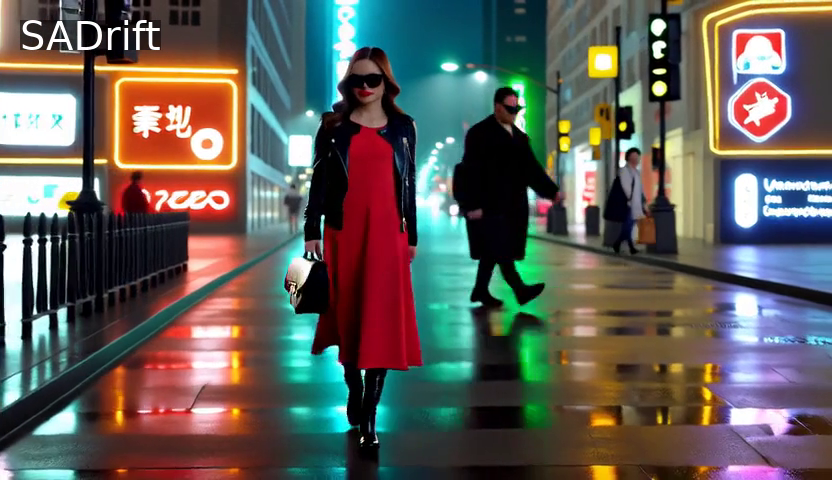}
        \caption{\footnotesize $t=1.5\,\mathrm{s}$}
    \end{subfigure} \hfill
    \begin{subfigure}{0.23\linewidth}
        \centering
        \paperfigure[width=\linewidth]{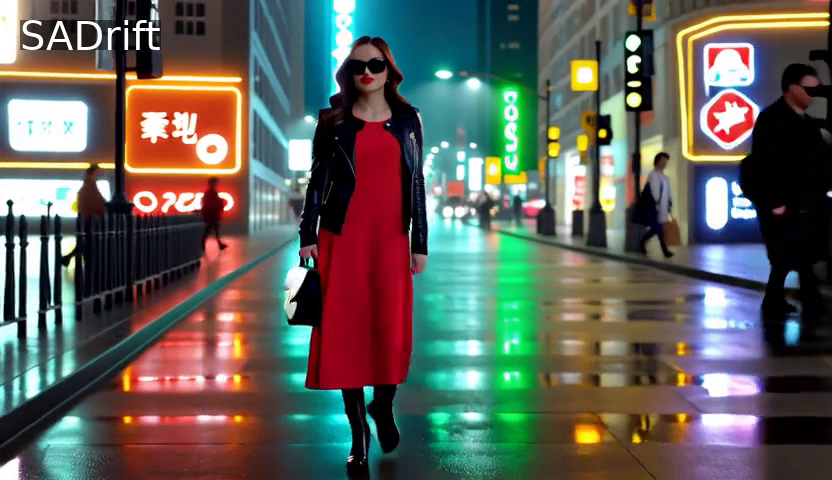}
        \caption{\footnotesize $t=3.5\,\mathrm{s}$}
    \end{subfigure} \hfill
    \begin{subfigure}{0.23\linewidth}
        \centering
        \paperfigure[width=\linewidth]{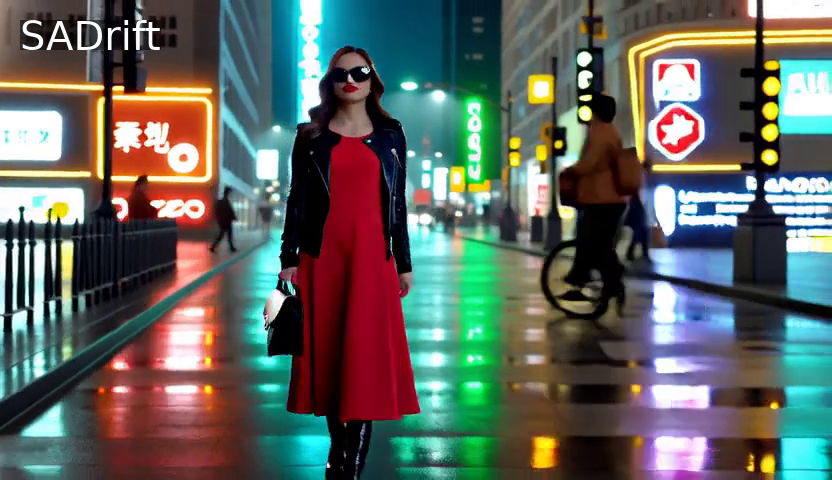}
        \caption{\footnotesize $t=5.0\,\mathrm{s}$}
    \end{subfigure}
    \vspace{-0.1cm}
    \caption{Qualitative comparison at few-step settings (4 NFE). Both sequences are generated using the prompt: ``\textit{A stylish woman walks down a Tokyo street filled with warm glowing neon and animated city signage. She wears a black leather jacket, a long red dress, and black boots, and carries a black purse. She wears sunglasses and red lipstick. She walks confidently and casually. The street is damp and reflective, creating a mirror effect of the colorful lights. Many pedestrians walk about.}'' Results are obtained using \emph{TurboDiffusion}~\citep{zhang2025turbodiffusion} on the \emph{Wan2.1} text-to-video model~\citep{wan2025wan}.}
    \label{fig:results_4nfe}
    \vspace{-0.3cm}
\end{figure*}

To mitigate conditional-mean concentration without retraining or extra model calls, 
we introduce \emph{Self-Aligned Drift} (SADrift). It estimates a
corrective drift from the difference between the current velocity and
an exponential moving average of past predictions, and integrates it
with Gaussian fluctuations via a local Ornstein--Uhlenbeck (OU)
transition. When the noise scale is calibrated from the model's response to
the previous perturbation, the update forms a damped
non-equilibrium memory process \citep{zwanzig1961memory,mori1965transport}
that helps restore omitted variation at coarse step sizes.

In summary, our contributions are threefold.  First, we develop SADrift, an inference-time sampling correction
that requires no retraining or additional NFE.  
Second, we quantify the covariance deficit of a population Euler step in linear FM and relate it to trajectory acceleration. We also derive conditions for reducing the leading local covariance error in the presence of stochastic history and calibration bias. 
Third, we demonstrate improvements on pretrained image and video models. On ImageNet-256, SADrift reduces Euler FID from 8.35 to 3.82 at 10 NFE ($54.3\%$) and Heun2 FID from 2.20 to 2.00 at 20 steps ($9.1\%$, surpassing the 250-step SiT-XL/2 benchmark of 2.06; Tables~\ref{tab:final_sorted_and_fixed}
and~\ref{tab:sota_final_paradigms}), with consistent gains on SiT-adapted DPM-Solver++ under the same sampling budgets. On Wan2.1-1.3B with TurboDiffusion, SADrift improves VBench temporal flickering, subject consistency, and background consistency at 4 NFE
(Figure~\ref{fig:vbench_results}).

\section{Preliminaries}
\label{sec:preliminaries}
We begin by reviewing score-based diffusion and its connection to
probability-flow ODEs. We then introduce linear flow matching and use
Doob's $h$-transform to describe how conditioning on a target endpoint
modifies the generative dynamics.

\subsection{Score-based diffusion and stochastic exploration}
\label{subsec:score_exploration}
Consider a generative diffusion $\vect{x}_t\in\R^D$ with smooth
marginal density $p_t$, evolving from noise at $t=0$ to data at $t=1$:
\begin{equation}
 \dd\vect{x}_t=\vect{b}(\vect{x}_t,t)\,\dd t+g(t)\,\dd\vect{w}_t,
 \qquad \vect{s}(\vect{x},t)=\nabla_{\vect{x}}\log p_t(\vect{x}).
 \label{eq:generative_diffusion}
\end{equation}
Here $\vect{w}_t$ is standard Brownian motion, $g(t)$ is a scalar
diffusion coefficient, and $\vect{s}$ is the score.
The probability-flow velocity associated with this SDE is
\citep{song2021score}
\begin{equation}
 \vect{v}(\vect{x},t)=\vect{b}(\vect{x},t)
                         -\frac{g(t)^2}{2}\vect{s}(\vect{x},t).
 \label{eq:score_flow_relation}
\end{equation}
The Fokker--Planck equation reduces to the continuity equation, which
defines the associated probability-flow ODE:
\begin{equation}
 \partial_t p_t+\nabla\cdot(p_t\vect{v})=0,
 \qquad \dot{\vect{x}}(t)=\vect{v}(\vect{x}(t),t).
 \label{eq:continuity}
\end{equation}
The SDE and ODE thus share the same marginal densities. Conversely,
given a probability-flow velocity $\vect{v}$, we can introduce
Brownian motion while preserving these marginals by choosing
$\vect{b}=\vect{v}+g^2\vect{s}/2$. The score correction compensates
for the diffusion introduced by the noise.

\subsection{Flow matching and conditional-mean concentration}
\label{subsec:fm_concentration}
Flow matching learns a probability-flow velocity directly
\citep{lipman2023flow}. Let $\boldsymbol{\epsilon}\sim\mathcal{N}(\zero,\Id)$ and
$\vect{x}_{\mathrm{data}}\sim p_{\mathrm{data}}$ be independent,
with finite second moments. Here $\Id$ is the identity matrix in $\R^D$.
For linear interpolation, define
\begin{equation}
 \vect{x}_t=(1-t)\boldsymbol{\epsilon}+t\vect{x}_{\mathrm{data}},
 \qquad \vect{u}=\vect{x}_{\mathrm{data}}-\boldsymbol{\epsilon}.
 \label{eq:population_path}
\end{equation}
The population minimizer of the squared-error objective is the
conditional mean velocity $\vect{v}$. We denote the conditional
covariance around this mean by $\mat{C}$:
\begin{equation}
 \vect{v}(\vect{x},t)=\E[\vect{u}\mid\vect{x}_t=\vect{x}],
 \qquad \mat{C}(\vect{x},t)=\Cov(\vect{u}\mid\vect{x}_t=\vect{x}).
 \label{eq:population_moments}
\end{equation}
Here $\mat{C}(\vect{x},t)\in\R^{D\times D}$ is symmetric and positive
semidefinite, and $\vect{v}$ satisfies Eq.~\eqref{eq:continuity}.
Although the paired paths in Eq.~\eqref{eq:population_path} are
straight, the marginal ODE paths can curve as the conditional velocity
changes. 
Gaussian conditioning also gives
\begin{equation}
 \vect{s}(\vect{x},t)
 =\frac{t\vect{v}(\vect{x},t)-\vect{x}}{1-t},\qquad 0<t<1.
 \label{eq:fm_score_identity}
\end{equation}
Under the usual regularity conditions, this score can be substituted
into Eq.~\eqref{eq:score_flow_relation} to construct a diffusion with
the same continuous-time marginals as linear FM. An Euler approximation
introduces a further averaging effect: the conditional mean velocity
advances the sample to the conditional mean of the next paired state.
We quantify the resulting loss of variation in
Section~\ref{subsec:corrective_current}.

\subsection{Conditional bridges and the Doob \texorpdfstring{$h$}{h}-transform}
\label{subsec:conditional_bridges}
The score--flow relation also describes how endpoint conditioning changes the probability flow.  
Let $q_{1|t}(\vect{y}\mid\vect{x})$ be the transition density of the
diffusion in Eq.~\eqref{eq:generative_diffusion} to a terminal point
$\vect{y}$ with $p_1(\vect{y})>0$. For
$h_{\vect{y}}(\vect{x},t)=q_{1|t}(\vect{y}\mid\vect{x})>0$, the Doob
$h$-transform gives the conditioned drift \citep{doob1953stochastic}
\begin{equation}
 \vect{b}^{(\vect{y})}(\vect{x},t)=\vect{b}(\vect{x},t)
                    +g(t)^2\nabla_{\vect{x}}\log h_{\vect{y}}(\vect{x},t),
 \label{eq:doob_bridge_drift}
\end{equation}
while leaving the diffusion coefficient $g(t)$ unchanged.
At intermediate times $0<t<1$ where these quantities are smooth, the
conditioned marginal density is
$p_t^{(\vect{y})}(\vect{x})=p_t(\vect{x})h_{\vect{y}}(\vect{x},t)/p_1(\vect{y})$.
Consequently, its score and probability-flow velocity satisfy
\begin{equation}
 \vect{s}^{(\vect{y})}(\vect{x},t)=\vect{s}(\vect{x},t)+\nabla_{\vect{x}}\log h_{\vect{y}}(\vect{x},t),
 \qquad
 \vect{v}^{(\vect{y})}(\vect{x},t)=\vect{v}(\vect{x},t)
 +\frac{g(t)^2}{2}\nabla_{\vect{x}}\log h_{\vect{y}}(\vect{x},t).
 \label{eq:bridge_score_flow}
\end{equation}

In linear FM, this bridge structure connects directly to the paired
interpolation in Eq.~\eqref{eq:population_path}. Reversing the linear
Gaussian noising process associated with
$p_{t|1}(\vect{x}\mid\vect{y})=\mathcal{N}(t\vect{y},(1-t)^2\Id)$
yields a canonical generative SDE on $0<t<1$ with diffusion coefficient
$g(t)^2=2(1-t)/t$. As shown in Appendix~\ref{app:moment_proofs}, its
forward transition density matches the FM posterior exactly,
$q_{1|t}(\vect{y}\mid\vect{x})=p_{1|t}(\vect{y}\mid\vect{x})$. Using
Bayes' rule and Eq.~\eqref{eq:fm_score_identity} yields the Doob bridge
score, and substituting it into Eq.~\eqref{eq:bridge_score_flow} gives
the conditioned velocity:
\begin{equation}
 \nabla_{\vect{x}}\log h_{\vect{y}}(\vect{x},t)
 =\frac{t}{1-t}\bigl(\vect{u}(\vect{x},\vect{y},t)-\vect{v}(\vect{x},t)\bigr),
 \qquad
 \vect{v}^{(\vect{y})}(\vect{x},t)=\vect{u}(\vect{x},\vect{y},t),
 \label{eq:doob_bridge_score}
\end{equation}
where $\vect{u}(\vect{x},\vect{y},t)=(\vect{y}-\vect{x})/(1-t)$ is the
paired velocity corresponding to
$(\vect{x}_t,\vect{x}_{\mathrm{data}})=(\vect{x},\vect{y})$.
Thus, each paired velocity in linear FM is the exact Doob-conditioned
probability-flow velocity for its endpoint, and the marginal field
$\vect{v}(\vect{x},t)=\E[\vect{v}^{(\vect{y})}(\vect{x},t)\mid\vect{x}_t=\vect{x}]$
averages these endpoint-specific bridges over the posterior
$q_{1|t}(\cdot\mid\vect{x})$. The spread removed by this averaging is
governed directly by the Doob score:
\begin{equation}
 \mat{C}(\vect{x},t)
 =\Cov\bigl(\vect{v}^{(\vect{y})}(\vect{x},t)\mid\vect{x}_t=\vect{x}\bigr)
 =\left(\frac{1-t}{t}\right)^2
  \Cov\bigl(\nabla_{\vect{x}}\log h_{\vect{y}}(\vect{x},t)\mid\vect{x}_t=\vect{x}\bigr),
 \label{eq:doob_covariance_fisher}
\end{equation}
which equals $((1-t)/t)^2$ times the posterior Fisher information
matrix of $q_{1|t}(\cdot\mid\vect{x})$ with respect to $\vect{x}$.
In Section~\ref{sec:method}, these bridge identities link the finite-step
covariance deficit of Euler sampling directly to the Jacobian of the
velocity field.

\section{Method}
\label{sec:method}
We first quantify the covariance deficit of a population Euler step in
linear FM and relate it to trajectory acceleration. We then use velocity
history to construct a correction and integrate it with Gaussian
fluctuations through a local OU process. Finally, we analyze the
resulting sampler's leading local distributional error.

\subsection{ 
Conditional-mean concentration and its corrective drift
}
\label{subsec:corrective_current}
For $h>0$ with $t+h\leq1$ and an input $\vect{x}_t\sim p_t$, the
population Euler proposal satisfies
\begin{equation}
 \vect{y}=\vect{x}_t+h\vect{v}(\vect{x}_t,t)
         =\E[\vect{x}_{t+h}\mid\vect{x}_t].
 \label{eq:euler_conditional_mean}
\end{equation}
This follows directly from the paired interpolation
$\vect{x}_{t+h}=\vect{x}_t+h\vect{u}$. Taking the conditional mean
preserves the overall mean but removes the conditional variation,
as formalized below.

\begin{proposition}[Conditional-mean concentration]
\label{prop:covariance_deficit}
The proposal in Eq.~\eqref{eq:euler_conditional_mean} has the same mean
as $\vect{x}_{t+h}$. For every convex $\varphi$ with finite expectations,
$\E[\varphi(\vect{y})]\leq\E[\varphi(\vect{x}_{t+h})]$, and
\begin{equation}
 \Cov(\vect{x}_{t+h})-\Cov(\vect{y})=h^2\E[\mat{C}(\vect{x}_t,t)].
 \label{eq:covariance_deficit}
\end{equation}
The covariance deficit is positive semidefinite and vanishes exactly
when $\vect{u}$ is determined by $\vect{x}_t$ almost surely.
\end{proposition}

At $t=0$ and $h=1$, independence in Eq.~\eqref{eq:population_path}
gives $\vect{y}=\E[\vect{x}_{\mathrm{data}}]$: a single Euler step
collapses all initial samples to the data mean. The proposition
quantifies the same averaging effect over shorter intervals.
Continuous integration of the population field reproduces the
target marginals; the covariance loss arises from replacing that
transport with a finite Euler update.

To recover the omitted covariance, we relate it to how the population
velocity changes along an ODE trajectory. Writing the velocity Jacobian
as $\mat{J}_{\vect{v}}=(\partial_{x_j}v_k)_{1\leq k,j\leq D}$, we define
the trajectory acceleration by
\begin{equation}
 \vect{a}(\vect{x},t)=\partial_t\vect{v}(\vect{x},t)
                 +\mat{J}_{\vect{v}}(\vect{x},t)\vect{v}(\vect{x},t).
 \label{eq:material_acceleration}
\end{equation}
For a matrix field $\mat{B}$, we use the row-wise divergence
$(\nabla\cdot\mat{B})_k=\sum_j\partial_{x_j}B_{kj}$.
Since $\vect{u}$ is constant along each paired path, its velocity
moment equation is
\begin{equation}
 \partial_t(p_t\vect{v})
 +\nabla\cdot\bigl(p_t\vect{v}\vect{v}^{\top}+p_t\mat{C}\bigr)=\zero.
 \label{eq:velocity_moment}
\end{equation}
Combining this equation with continuity gives
\begin{equation}
 \boxed{p_t\vect{a}=-\nabla\cdot(p_t\mat{C})}.
 \label{eq:covariance_current}
\end{equation}
For a smooth test function $\varphi$, integration by parts expresses the
effect of this acceleration in terms of the conditional covariance.
With $\mat{B}:\mat{H}=\operatorname{tr}(\mat{B}^{\top}\mat{H})$ and
vanishing boundary terms, we obtain
\begin{equation}
 \E[\nabla\varphi(\vect{x}_t)^\top\vect{a}(\vect{x}_t,t)]
 =\E[\mat{C}(\vect{x}_t,t):\nabla^2\varphi(\vect{x}_t)].
 \label{eq:weak_current}
\end{equation}
Taylor expansion of the next paired state and the Euler proposal,
under the corresponding smoothness and moment conditions, gives
\begin{equation}
 \E[\varphi(\vect{x}_{t+h})]-\E[\varphi(\vect{y})]
 =\frac{h^2}{2}\E[\mat{C}(\vect{x}_t,t):\nabla^2\varphi(\vect{x}_t)]
   +\mathcal{O}(h^3).
 \label{eq:euler_weak_deficit}
\end{equation}
Comparing Eqs.~\eqref{eq:weak_current} and
\eqref{eq:euler_weak_deficit} shows that a displacement
$h^2\vect{a}/2$ matches the leading weak contribution omitted by an
Euler step, yielding the corrected proposal
\begin{equation}
 \vect{y}^{\star}=\vect{x}_t+h\vect{v}(\vect{x}_t,t)
                         +\frac{h^2}{2}\vect{a}(\vect{x}_t,t).
 \label{eq:ideal_correction}
\end{equation}
In particular, Eq.~\eqref{eq:covariance_current} gives 
\begin{equation}
 \E[\vect{a}(\vect{x}_t,t)]=\zero,\qquad
 \Cov(\vect{x}_t,\vect{a}(\vect{x}_t,t))=\E[\mat{C}(\vect{x}_t,t)].
 \label{eq:acceleration_covariance}
\end{equation}

From the bridge perspective of Section~\ref{subsec:conditional_bridges},
the Euler deficit $h^2\E[\mat{C}(\vect{x}_t,t)]$ arises because
replacing the endpoint-conditioned velocities $\vect{v}^{(\vect{y})}$
with their marginal average $\vect{v}$ eliminates the posterior score
$\nabla_{\vect{x}}\log h_{\vect{y}}$. Unlike explicit Doob conditioning,
which shifts the terminal distribution toward a specific endpoint, the
acceleration displacement $h^2\vect{a}/2$ satisfies
$\E[\vect{a}(\vect{x}_t,t)]=\zero$, preserving the marginal mean while
recovering the omitted covariance at leading order via its correlation
with $\vect{x}_t$. We thus estimate $\vect{a}$ from velocity history to
form a corrective drift without external targets or explicit derivatives
(derivations in Appendix~\ref{app:moment_proofs}).

\subsection{Self-aligned memory and stochastic refinement}
\label{subsec:reversed_momentum}
At inference time, we have access to the frozen field
$\vect{v}_\theta$, including its conditioning inputs and any guidance
rule. We approximate its trajectory acceleration using the difference
between the current velocity and an exponential moving average of past
predictions.
For a grid $0=t_0<\cdots<t_N=1$, write $h_i=t_{i+1}-t_i$ and
$\vect{v}_i=\vect{v}_\theta(\vect{x}_i,t_i)$, where $\vect{x}_i$ is the
numerical state. We update the velocity history once per integration
interval using only $\vect{v}_i$, and compare $\vect{v}_i$ with the
prior moving average:
\begin{equation}
 \vect{d}_i=\vect{v}_i-\vect{m}_i,\qquad
 \vect{m}_{i+1}=\beta\vect{m}_i+(1-\beta)\vect{v}_i,\qquad 0\leq\beta<1.
 \label{eq:momentum_update}
\end{equation}
With $\vect{m}_0=\vect{v}_0$, expanding the recursion expresses the
residual as a weighted sum of velocity changes:
\begin{equation}
 \vect{d}_i=\sum_{j=0}^{i-1}\beta^{i-1-j}(\vect{v}_{j+1}-\vect{v}_j),
 \qquad \vect{d}_0=\zero.
 \label{eq:history_kernel}
\end{equation}
Because the residual accumulates velocity changes across several
intervals, we divide by their effective time lag to obtain an
acceleration estimate:
\begin{equation}
 \ell_0=0,\qquad \ell_{i+1}=h_i+\beta\ell_i,\qquad
 \hat{\vect{a}}_i=\frac{\vect{d}_i}{\ell_i}\quad(i\geq1).
 \label{eq:history_lag}
\end{equation}
We set $\hat{\vect{a}}_0=\zero$. The effective lag equals
$\sum_{j<i}\beta^{i-1-j}h_j>0$ for $i\geq1$ and reduces to
$\ell_i=h(1-\beta^i)/(1-\beta)$ on a uniform grid. Along a smooth ODE
trajectory, a Taylor expansion shows that $\hat{\vect{a}}_i$
approximates the trajectory acceleration; under stochastic refinement,
past predictions also reflect responses to the injected noise, which we
account for in Section~\ref{sec:local_theory}. Feature modulation
within this history-drift branch is noted in
Appendix~\ref{app:history_feature_weights}.

To complement the directed history correction with isotropic noise,
we use the closest isotropic approximation to the conditional velocity
covariance as the scalar calibration target:
\begin{equation}
 c(\vect{x},t)=\frac{\operatorname{tr}\mat{C}(\vect{x},t)}{D}
       =\underset{s\geq0}{\arg\min}\,
           \|\mat{C}(\vect{x},t)-s\Id\|_F^2.
 \label{eq:isotropic_covariance_target}
\end{equation}
Here $\|\cdot\|_F$ is the Frobenius norm, and $c(\vect{x},t)$ is
the mean conditional velocity variance per coordinate. Differentiating
$\vect{v}(\vect{x},t)=\int\vect{u}(\vect{x},\vect{y},t)\,h_{\vect{y}}(\vect{x},t)\,\dd\vect{y}$
with respect to $\vect{x}$ and applying the Doob score identity in
Eq.~\eqref{eq:doob_bridge_score} directly yields, for $0<t<1$,
\begin{equation}
 t\mat{C}(\vect{x},t)=\Id+(1-t)\mat{J}_{\vect{v}}(\vect{x},t).
 \label{eq:velocity_covariance_jacobian}
\end{equation}
Taking the trace expresses $c(\vect{x},t)$ through the velocity
divergence. We estimate this divergence from the model's response to
the previous Gaussian perturbation, reusing information already
available during sampling. We write the previous Gaussian perturbation
as $\nu_{i-1}\boldsymbol{\xi}_{i-1}$ with
$\boldsymbol{\xi}_{i-1}\sim\mathcal{N}(\zero,\Id)$ and coordinate
standard deviation $\nu_{i-1}>0$. For $1\leq i<N$, Gaussian integration
by parts (Stein's identity~\citep{kattumannil2009stein}) yields the
estimator
\begin{equation}
 \tilde{c}_i=\frac{1}{t_i}
 \left(1+\frac{1-t_i}{D\nu_{i-1}}\vect{d}_i^\top\boldsymbol{\xi}_{i-1}\right),
 \qquad \hat{c}_i=\operatorname{clip}(\tilde{c}_i).
 \label{eq:noise_feedback}
\end{equation}
Here the inner product measures the velocity response along the known
perturbation. Because the prior memory is independent of this draw,
subtracting it acts as a control variate that bounds the small-step
probe variance while leaving its expectation unchanged
(Appendix~\ref{app:local_proof}). The clipping rule and fixed initial
scale $\hat{c}_0$ are described in Appendix~\ref{app:noise_settings}. 
The $\operatorname{clip}$ operator keeps the noise scale within a
bounded positive interval, at the cost of a bias that we quantify
in Section~\ref{sec:local_theory}.

We combine the history correction and calibrated noise in a local OU
process around the base solver's proposal. Let $\vect{y}_i$ denote this
proposal, computed using the starting velocity $\vect{v}_i$; for Euler,
$\vect{y}_i=\vect{x}_i+h_i\vect{v}_i$. Mean reversion provides damping of the history drift that adapts to the step size, while the diffusion
amplitude is variance-matched to the remaining isotropic variance. The
refinement displacement follows
\begin{equation}
 \dd\vect{z}_i(\tau)=(-\kappa\vect{z}_i(\tau)+\vect{r}_i)\,\dd\tau
       +\sqrt{h_i}\sigma_i\,\dd\vect{w}_i(\tau),
 \quad \vect{z}_i(0)=\zero,\quad 0\leq\tau\leq h_i.
 \label{eq:memory_ou}
\end{equation}
The Brownian motion is independent across steps.
The factor $\sqrt{h_i}$ ensures that the random displacement scales as
$\mathcal{O}(h_i)$ for bounded $\sigma_i$, so its covariance matches
the $\mathcal{O}(h_i^2)$ scale of the Euler deficit. 
Choose a fixed history weight $0<\lambda<1$ and damping rate
$\kappa>0$, and define
\begin{equation}
 b_i=\frac{1-\mathrm{e}^{-\kappa h_i}}{\kappa},\qquad
 \alpha_i=\frac{\lambda b_i}{h_i},\qquad
 \nu_i^2=h_i^2(1-\alpha_i)\hat{c}_i.
 \label{eq:ou_coefficients}
\end{equation}
To match these coefficients in the exact OU transition (Eq.~\eqref{eq:sadrift_update}), we set 
\begin{equation}
 \vect{r}_i=\frac{\lambda h_i}{2}\hat{\vect{a}}_i,\qquad
 \sigma_i^2=\frac{2\kappa\nu_i^2}{h_i(1-\mathrm{e}^{-2\kappa h_i})}.
 \label{eq:ou_parameters}
\end{equation}
Here $\alpha_i$ decreases with $h_i$, applying stronger damping on
coarser steps and approaching $\lambda$ as $h_i\to0$; since
$0<\alpha_i<\lambda<1$, the noise variance is positive, and the two
components satisfy
\begin{equation}
 b_i\vect{r}_i=\frac{\alpha_i h_i^2}{2}\hat{\vect{a}}_i,
 \qquad \alpha_i+\frac{\nu_i^2}{h_i^2\hat{c}_i}=1.
 \label{eq:variance_budget}
\end{equation}
By Eq.~\eqref{eq:acceleration_covariance}, for an input from $p_{t_i}$,
the ideal history displacement $\alpha_i h_i^2\vect{a}/2$ accounts for
an $\alpha_i$ fraction of Euler's leading covariance deficit
$h_i^2\E[\mat{C}]$, while the noise supplies the remaining
$1-\alpha_i$ fraction of the estimated isotropic component. Because
$\alpha_i=\lambda b_i/h_i$ already incorporates the damping factor
$b_i<h_i$, this split reflects the drift actually accumulated during
the OU transition.

For  steps $0\leq i<N-1$, the exact OU transition gives
\begin{equation}
 \boxed{\vect{x}_{i+1}=\vect{y}_i+
       \frac{\alpha_i h_i^2}{2}\hat{\vect{a}}_i+
       \nu_i\boldsymbol{\xi}_i,\qquad
       \boldsymbol{\xi}_i\sim\mathcal{N}(\zero,\Id)}.
 \label{eq:sadrift_update}
\end{equation}
Let $\mathcal{H}_i$ contain all states, model evaluations, and previous
Gaussian draws available before sampling $\boldsymbol{\xi}_i$.
Conditional on $\mathcal{H}_i$, every coefficient in the update is
fixed and $\boldsymbol{\xi}_i$ is independent. In particular,
\begin{equation}
 \E[\|\vect{x}_{i+1}-\vect{y}_i\|^2\mid\mathcal{H}_i]
 =\frac{\alpha_i^2h_i^4}{4}\|\hat{\vect{a}}_i\|^2+D\nu_i^2.
 \label{eq:ou_second_moment}
\end{equation}
At the final step $i=N-1$, the Gaussian term $\nu_i\boldsymbol{\xi}_i$ is omitted.

Algorithm~\ref{alg:sadrift} summarizes the full sampling loop. At
each subsequent step, evaluating $\vect{v}_\theta$ at the refined
state supplies the base solver's starting velocity and updates both
the history and noise estimate; any additional evaluations come only
from the base solver, not the OU refinement. The sampling state becomes Markovian when augmented with the stored
memory and perturbation variables and any base-solver history
(Appendix~\ref{app:memory_view}).

\begin{algorithm}[t]
\caption{SADrift with memory and noise-response calibration}
\label{alg:sadrift}
\begin{algorithmic}[1]
\Require Frozen field $\vect{v}_\theta$, $\vect{x}_0\sim\mathcal{N}(\zero,\Id)$, grid $\{t_i\}_{i=0}^{N}$
\Require $0\leq\beta<1$, $0<\lambda<1$, $\kappa>0$
\Require Base ODE solver and fixed initial scale $\hat{c}_0$ (Appendix~\ref{app:noise_settings})
\State $\ell_0\gets0$
\For{$i=0,\ldots,N-1$}
 \State $h_i\gets t_{i+1}-t_i$, \quad $\vect{v}_i\gets\vect{v}_\theta(\vect{x}_i,t_i)$
 \If{$i=0$}
  \State $\vect{m}_0\gets\vect{v}_0$, \quad $\hat{\vect{a}}_0\gets\zero$
 \Else
  \State $\vect{d}_i\gets\vect{v}_i-\vect{m}_i$, \quad $\hat{\vect{a}}_i\gets\vect{d}_i/\ell_i$
  \State Compute $\tilde{c}_i,\hat{c}_i$ from Eq.~\eqref{eq:noise_feedback}
 \EndIf
 \State Compute $b_i,\alpha_i,\nu_i$ from Eq.~\eqref{eq:ou_coefficients}
 \State $\vect{y}_i\gets$ base solver proposal using $\vect{x}_i,\vect{v}_i,h_i$
 \If{$i < N-1$}
  \State Draw independent $\boldsymbol{\xi}_i\sim\mathcal{N}(\zero,\Id)$
  \State $\vect{x}_{i+1}\gets\vect{y}_i+(\alpha_i h_i^2/2)\hat{\vect{a}}_i+\nu_i\boldsymbol{\xi}_i$
 \Else
  \State $\vect{x}_{i+1}\gets\vect{y}_i+(\alpha_i h_i^2/2)\hat{\vect{a}}_i$  
 \EndIf
 \State $\vect{m}_{i+1}\gets\beta\vect{m}_i+(1-\beta)\vect{v}_i$, \quad $\ell_{i+1}\gets h_i+\beta\ell_i$
 \State Store $\boldsymbol{\xi}_i,\nu_i$ for the next probe if $i<N-1$
\EndFor
\State \Return $\vect{x}_N$
\end{algorithmic}
\end{algorithm}

\subsection{Distributional effect of stochastic self-correction}
\label{sec:local_theory}
Because random perturbations affect both the sample and the velocities
stored in memory, we analyze the history error jointly with the
numerical state. We consider Algorithm~\ref{alg:sadrift} with Euler base
proposals. Let $h=\max_i h_i$ and consider quasi-uniform grids,
$\rho h\leq h_i\leq h$, for a fixed $\rho>0$. The assumptions in
Appendix~\ref{app:history} ensure uniform moments and justify Taylor
expansion along the stochastic updates.

We bound the joint-moment history error at $\mathcal{O}(h)$
(Proposition~\ref{prop:stochastic_history}, Appendix~\ref{app:history})
and obtain the exact mean of the unclipped probe $\tilde{c}_i$ via
Gaussian integration by parts
(Proposition~\ref{prop:noise_calibration}, Appendix~\ref{app:local_proof}).

We now combine the history bound and calibration identity to compare
one corrected step with exact transport from the same numerical input.
Let $\vect{x}_i^+=\Phi_{t_i,t_{i+1}}(\vect{x}_i)$, where $\Phi$ is the
population ODE flow. Write $\mat{C}_i=\mat{C}(\vect{x}_i,t_i)$ and define
\begin{equation}
 \bar{\mat{C}}_i=\E[\mat{C}_i],\qquad
 \bar{c}_i=\frac{\operatorname{tr}\bar{\mat{C}}_i}{D},\qquad
 \varepsilon_i=\E[\hat{c}_i-\tilde{c}_i].
 \label{eq:calibration_bias}
\end{equation}
Here $\bar{c}_i=\E[c(\vect{x}_i,t_i)]$, and $\varepsilon_i$ is the
mean bias introduced by clipping.

\begin{theorem}[Local correction of conditional-mean concentration]
\label{thm:local_distribution}
Suppose the sampler uses Euler base proposals under the population
field and starts from the standard Gaussian prior. Under the conditions
of Appendix~\ref{app:local_proof}, for  steps
$1\leq i<N-1$ and $\varphi\in C_b^4(\R^D)$,  
\begin{equation}
 \E[\varphi(\vect{x}_i^+)]-\E[\varphi(\vect{x}_{i+1})]
 =\frac{h_i^2(1-\alpha_i)}{2}
 \E[(\mat{C}_i-\hat{c}_i\Id):\nabla^2\varphi(\vect{x}_i)]
 +\mathcal{O}(h^3).
 \label{eq:local_weak_correction}
\end{equation}
The means differ by $\mathcal{O}(h^3)$, and
\begin{equation}
 \Cov(\vect{x}_i^+)-\Cov(\vect{x}_{i+1})
 =h_i^2(1-\alpha_i)
   [\bar{\mat{C}}_i-(\bar{c}_i+\varepsilon_i)\Id]+\mathcal{O}(h^3).
 \label{eq:local_covariance_correction}
\end{equation}
The covariance remainder is bounded in Frobenius norm.
\end{theorem}

The history displacement supplies an $\alpha_i$ fraction of the
leading covariance deficit, while the Gaussian term compensates for
the isotropic component of the remainder. The residual covariance
error depends on the anisotropy of $\bar{\mat{C}}_i$ and the clipping
bias $\varepsilon_i$.
Compared with the Euler error
$h_i^2\bar{\mat{C}}_i+\mathcal{O}(h^3)$, the leading corrected error has Frobenius norm at most $1-\alpha_i$ times that of Euler when $|\varepsilon_i|\leq \bar{c}_i$. 
If $\varepsilon_i=0$, the leading error has zero trace, so
total variance is recovered to this order; the remaining covariance
error is proportional to $\bar{\mat{C}}_i-\bar{c}_i\Id$.
For other smooth test functions,  Eq.~\eqref{eq:local_weak_correction} retains the explicit dependence on the state-dependent covariance, calibrated
scale, and Hessian of the test function.
These estimates describe the sampler through a local expansion with a
finite-step remainder; Eq.~\eqref{eq:sadrift_update} is exact for the local OU transition with fixed coefficients.

Although the leading error in Theorem~\ref{thm:local_distribution}
vanishes in the deterministic limit $\alpha_i\to1$ under the exact
population field as $h\to0$, finite step sizes and learned-field errors
introduce history lag, acceleration bias, and quadratic drift variance.  
With $\alpha_i<1$, these finite-step drift errors stay limited and
the probe variance bound remains finite, while the calibrated
Gaussian term supplies the remaining $(1-\alpha_i)$ share of the
isotropic variance. 
Appendix~\ref{app:local_proof} establishes non-asymptotic bounds on the probe variance and clipping bias and analyzes the learned-field
velocity, acceleration, and divergence errors.

\begin{figure}[t]
\vspace{-0.3cm}
    \centering
    \paperfigure[width=0.65\linewidth]{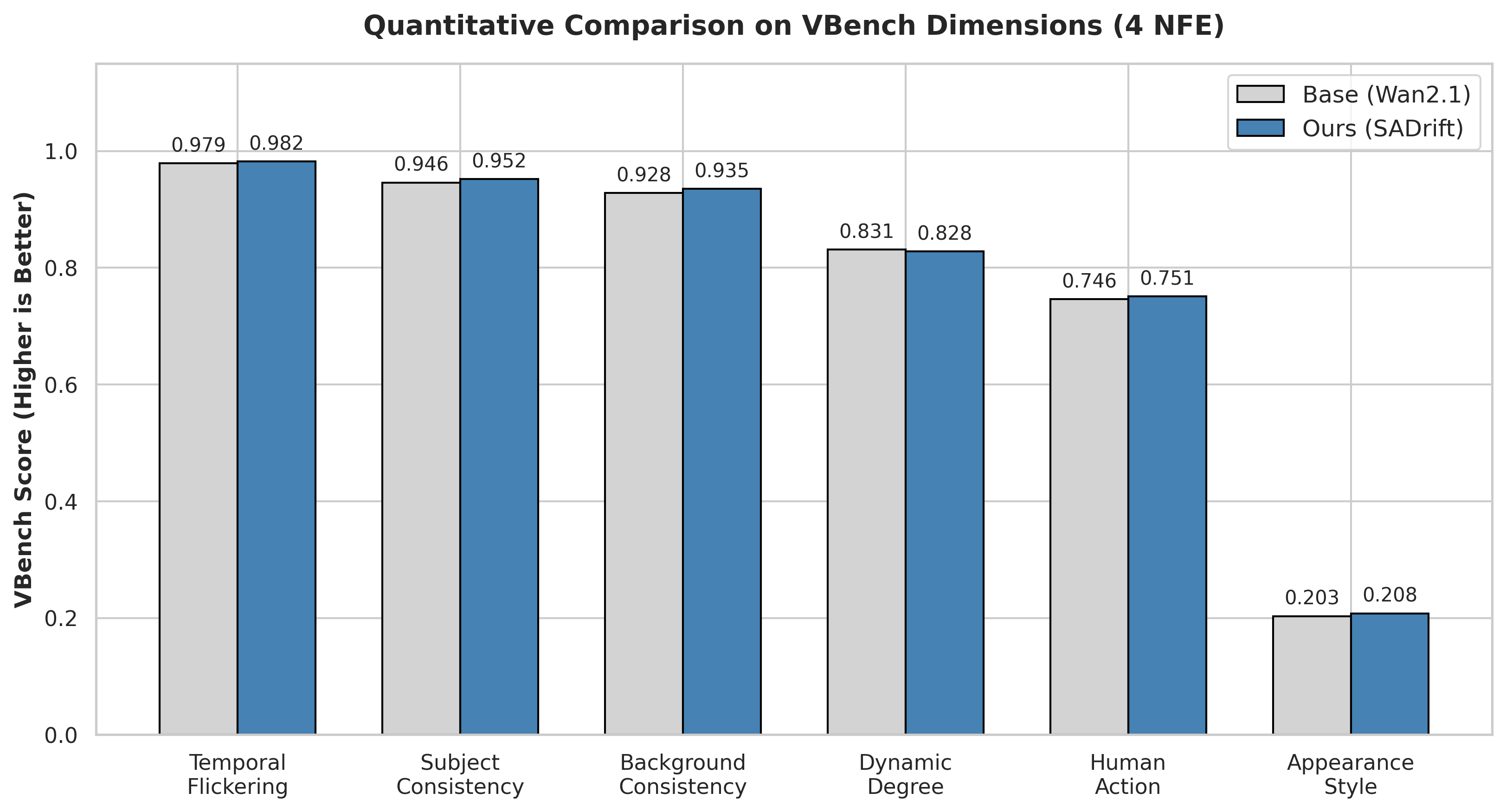}
    \caption{VBench evaluation scores for the Wan2.1 baseline and SADrift at 4 NFE.}
    \label{fig:vbench_results}
\end{figure}

\section{Experiments}
\label{sec:experiments}
We evaluate SADrift on ImageNet-$256\times 256$ image synthesis and
few-step video generation to assess whether velocity-history drift and
noise-response calibration improve sample quality under fixed sampling budgets. Across all evaluations, baseline and corrected samplers share
the same pretrained model, guidance scale, random draws, and evaluation
protocol.

\subsection{Experimental setup}
\label{subsec:exp_setup}
For image synthesis, we use the frozen pretrained SiT-XL/2 model (675M
parameters)~\citep{ma2024sit} with classifier-free guidance
(CFG)~\citep{ho2021classifierfree} at scale $1.5$, measuring FID, sFID,
Inception Score (IS), precision, and recall over 50,000 generated
samples. We apply SADrift to Euler, Heun2~\citep{karras2022elucidating}, and a
SiT-adapted DPM-Solver++~(2M)~\citep{lu2025dpm},  distinguishing integration steps from NFE. Euler and
DPM-Solver++~(2M) use one new call per step (the latter reuses the
prior data prediction), whereas Heun2 uses two (current state and
predicted endpoint). For each solver, the baseline and SADrift share
the time grid and NFE budget, as SADrift adds no extra calls.

Unless noted otherwise, we fix $(\beta,\kappa)=(0.9,1.0)$ and vary only
$\lambda$ (reported as $1+\lambda$ following guidance-scale conventions,
where $1.00$ denotes the base solver with both correction branches
disabled). Full protocols and ablation details are in
Appendix~\ref{app:experiments}.

\subsection{Few-step image generation}
\label{subsec:exp_imagenet}
Table~\ref{tab:final_sorted_and_fixed} summarizes few-step generation across step budgets and correction scales for Euler and Heun2. SADrift
consistently improves sample quality at every budget without extra NFE.
Gains are largest in the coarsest regimes where conditional-mean
concentration is most severe: at 5 and 10 NFE, SADrift reduces Euler
FID by $63.8\%$ ($52.64\to 19.06$) and $54.3\%$ ($8.35\to 3.82$),
respectively, alongside substantial gains in IS, sFID, and precision. 
On the stronger second-order Heun2 baseline, SADrift likewise lowers FID from $14.64$ to $8.45$ at 5 steps and from $3.15$ to $2.36$ at 10 steps.

\begin{table}[t]
\vspace{-0.3cm}
\centering
\caption{Performance of SiT-XL/2 on ImageNet $256\times 256$.
Within each base solver, we compare the baseline and
\textbf{SADrift} at the same step budget (1 NFE per step for Euler; 2 per step for Heun2) using the same random seed. Parentheses denote the overall correction scale
$1+\lambda$. Baseline rows are shaded gray, and
\colorbox{bestcell}{best} / \colorbox{secondcell}{second best}
results within each group are highlighted.}
\label{tab:final_sorted_and_fixed}
\small
\setlength{\tabcolsep}{4pt}
\renewcommand{\arraystretch}{1.05}
\begin{tabular}{llccccccc}
\toprule
\textbf{Steps} & \textbf{Method ($1+\lambda$)} & \textbf{IS $\uparrow$} & \textbf{($\Delta$ IS)} & \textbf{FID $\downarrow$} & \textbf{($\Delta$ FID)} & \textbf{sFID $\downarrow$} & \textbf{Prec. $\uparrow$} & \textbf{Rec. $\uparrow$} \\
\midrule
% --- Euler NFE 5 ---
\rowcolor{gray!10} \multirow{5}{*}{5} & Baseline (Euler) & 58.02 & - & 52.64 & - & 44.10 & 0.3692 & 0.4353 \\
      & SADrift (1.25) & 79.37 & (+36.8\%) & 36.33 & (-31.0\%) & 29.53 & 0.4707 & 0.4417 \\
      & SADrift (1.50) & 98.94 & (+70.5\%) & 25.66 & (-51.3\%) & 19.21 & 0.5554 & 0.4501 \\
      & SADrift (1.70) & \cellcolor{secondcell}\underline{112.93} & \underline{(+94.6\%)} & \cellcolor{secondcell}\underline{20.14} & \underline{(-61.7\%)} & \cellcolor{secondcell}\underline{13.61} & \cellcolor{secondcell}\underline{0.6068} & \cellcolor{secondcell}\underline{0.4647} \\
      & SADrift (1.75) & \cellcolor{bestcell}\textbf{116.03} & \textbf{(+100.0\%)} & \cellcolor{bestcell}\textbf{19.06} & \textbf{(-63.8\%)} & \cellcolor{bestcell}\textbf{12.52} & \cellcolor{bestcell}\textbf{0.6172} & \cellcolor{bestcell}\textbf{0.4660} \\
\cmidrule{1-9}
% --- Euler NFE 10 ---
\rowcolor{gray!10} \multirow{5}{*}{10} & Baseline (Euler) & 184.11 & - & 8.35 & - & 8.83 & 0.7303 & 0.5234 \\
      & SADrift (1.25) & 205.38 & (+11.6\%) & 5.44 & (-34.8\%) & 5.86 & 0.7717 & 0.5297 \\
      & SADrift (1.50) & 217.89 & (+18.3\%) & 4.23 & (-49.3\%) & \cellcolor{bestcell}\textbf{5.09} & 0.7939 & 0.5326 \\
      & SADrift (1.70) & \cellcolor{secondcell}\underline{223.84} & \underline{(+21.6\%)} & \cellcolor{secondcell}\underline{3.87} & \underline{(-53.7\%)} & \cellcolor{secondcell}\underline{5.54} & \cellcolor{secondcell}\underline{0.8065} & \cellcolor{secondcell}\underline{0.5328} \\
      & SADrift (1.75) & \cellcolor{bestcell}\textbf{224.74} & \textbf{(+22.1\%)} & \cellcolor{bestcell}\textbf{3.82} & \textbf{(-54.3\%)} & 5.75 & \cellcolor{bestcell}\textbf{0.8082} & \cellcolor{bestcell}\textbf{0.5346} \\
\cmidrule{1-9}
% --- Euler NFE 20 ---
\rowcolor{gray!10} \multirow{5}{*}{20} & Baseline (Euler) & 231.60 & - & 3.33 & - & 5.33 & 0.7902 & 0.5736 \\
      & SADrift (1.25) & 242.07 & (+4.5\%) & 2.70 & (-18.9\%) & \cellcolor{secondcell}\underline{4.44} & 0.8040 & \cellcolor{bestcell}\textbf{0.5769} \\
      & SADrift (1.50) & 248.75 & (+7.4\%) & 2.46 & (-26.1\%) & \cellcolor{bestcell}\textbf{4.40} & 0.8132 & \cellcolor{secondcell}\underline{0.5742} \\
      & SADrift (1.70) & \cellcolor{secondcell}\underline{251.91} & \underline{(+8.8\%)} & \cellcolor{bestcell}\textbf{2.44} & \textbf{(-26.7\%)} & 4.80 & \cellcolor{secondcell}\underline{0.8151} & 0.5683 \\
      & SADrift (1.75) & \cellcolor{bestcell}\textbf{252.60} & \textbf{(+9.1\%)} & \cellcolor{secondcell}\underline{2.45} & \underline{(-26.4\%)} & 4.94 & \cellcolor{bestcell}\textbf{0.8162} & 0.5682 \\
\midrule
% --- Heun2 NFE 5 ---
\rowcolor{gray!10} \multirow{5}{*}{5} & Baseline (Heun2) & 148.39 & - & 14.64 & - & 22.11 & 0.6590 & 0.5155 \\
      & SADrift (1.25) & 165.57 & (+11.6\%) & 11.04 & (-24.6\%) & 17.61 & 0.6899 & 0.5334 \\
      & SADrift (1.50) & 175.83 & (+18.5\%) & 9.07 & (-38.0\%) & 15.08 & 0.7096 & 0.5442 \\
      & SADrift (1.70) & \cellcolor{bestcell}\textbf{179.47} & \textbf{(+20.9\%)} & \cellcolor{secondcell}\underline{8.46} & \underline{(-42.2\%)} & \cellcolor{bestcell}\textbf{14.55} & \cellcolor{bestcell}\textbf{0.7143} & \cellcolor{bestcell}\textbf{0.5472} \\
      & SADrift (1.75) & \cellcolor{secondcell}\underline{179.37} & \underline{(+20.9\%)} & \cellcolor{bestcell}\textbf{8.45} & \textbf{(-42.3\%)} & \cellcolor{secondcell}\underline{14.64} & \cellcolor{secondcell}\underline{0.7137} & \cellcolor{secondcell}\underline{0.5458} \\
\cmidrule{1-9}
% --- Heun2 NFE 10 ---
\rowcolor{gray!10} \multirow{5}{*}{10} & Baseline (Heun2) & 233.24 & - & 3.15 & - & 6.59 & 0.7882 & 0.5852 \\
      & SADrift (1.25) & 241.66 & (+3.6\%) & 2.65 & (-15.9\%) & \cellcolor{secondcell}\underline{5.88} & 0.7977 & 0.5860 \\
      & SADrift (1.50) & 247.84 & (+6.3\%) & \cellcolor{secondcell}\underline{2.41} & \underline{(-23.5\%)} & \cellcolor{bestcell}\textbf{5.78} & 0.8027 & \cellcolor{secondcell}\underline{0.5910} \\
      & SADrift (1.70) & \cellcolor{secondcell}\underline{250.00} & \underline{(+7.2\%)} & \cellcolor{bestcell}\textbf{2.36} & \textbf{(-25.1\%)} & 6.01 & \cellcolor{secondcell}\underline{0.8056} & 0.5906 \\
      & SADrift (1.75) & \cellcolor{bestcell}\textbf{250.27} & \textbf{(+7.3\%)} & \cellcolor{bestcell}\textbf{2.36} & \textbf{(-25.1\%)} & 6.11 & \cellcolor{bestcell}\textbf{0.8059} & \cellcolor{bestcell}\textbf{0.5937} \\
\cmidrule{1-9}
% --- Heun2 NFE 20 ---
\rowcolor{gray!10} \multirow{5}{*}{20} & Baseline (Heun2) & 250.65 & - & 2.20 & - & 4.73 & 0.8009 & \cellcolor{secondcell}\underline{0.6000} \\
      & SADrift (1.25) & 253.43 & (+1.1\%) & 2.10 & (-4.5\%) & 4.61 & 0.8043 & 0.5996 \\
      & SADrift (1.50) & 256.40 & (+2.3\%) & \cellcolor{secondcell}\underline{2.04} & \underline{(-7.3\%)} & \cellcolor{bestcell}\textbf{4.57} & 0.8071 & 0.5992 \\
      & SADrift (1.70) & \cellcolor{secondcell}\underline{258.97} & \underline{(+3.3\%)} & \cellcolor{bestcell}\textbf{2.00} & \textbf{(-9.1\%)} & \cellcolor{secondcell}\underline{4.60} & \cellcolor{bestcell}\textbf{0.8094} & \cellcolor{bestcell}\textbf{0.6005} \\
      & SADrift (1.75) & \cellcolor{bestcell}\textbf{259.38} & \textbf{(+3.5\%)} & \cellcolor{bestcell}\textbf{2.00} & \textbf{(-9.1\%)} & 4.62 & \cellcolor{secondcell}\underline{0.8091} & 0.5986 \\
\midrule
\rowcolor{gray!10} 100 & ODE (Euler) & 253.16 & - & 2.12 & - & 4.47 & 0.8059 & 0.5981 \\
\rowcolor{gray!10} 100 & SDE (Heun) & 270.29 & - & 2.08 & - & 4.63 & 0.8260 & 0.5867 \\
\bottomrule
\end{tabular}
\end{table}

At 20 steps, Heun2 with SADrift achieves FID $2.00$, outperforming both
100-step ODE/SDE baselines on the same backbone and the published
250-step SiT-XL/2 benchmark ($2.06$; Table~\ref{tab:sota_final_paradigms}).
Under classifier-free guidance and pretrained-field approximation error,
surpassing high-NFE ODE integration suggests that finite-step history
extrapolation provides useful trajectory refinement beyond reducing asymptotic truncation error, consistent with the
higher precision and nearly unchanged recall at 20 steps.

The same trend holds for multistep high-order solvers. With
SiT-adapted DPM-Solver++~(2M), a fixed moderate scale ($1+\lambda=1.50$)
reduces FID by $40.0\%$ at 5 steps ($12.31\to 7.38$), $23.3\%$ at 10 steps
($3.57\to 2.73$), and $12.7\%$ at 20 steps ($2.46\to 2.15$;
Table~\ref{tab:paired_solvers} in Appendix~\ref{app:experiments}).  
On DPM-Solver++~(2M), the best correction weight shifts downward
from $\lambda=0.75$ at 5 steps to $\lambda=0.50$ at 10 and 20 steps,
which is consistent with avoiding over-correction on finer grids
since second-order solvers already capture the leading acceleration
term (Table~\ref{tab:dpm_sweep}; see Appendix~\ref{app:implementation}
for discussion). 

\begin{table}[t]
\vspace{-0.3cm}
\centering
\caption{Comparison with representative generative models  on ImageNet $256\times 256$. Epochs denote training epochs for published methods and additional fine-tuning epochs for SADrift ($0$, using the  pretrained SiT-XL/2 checkpoint). The SADrift row reports the best 20-step Heun2 result from Table~\ref{tab:final_sorted_and_fixed}.}
\label{tab:sota_final_paradigms}
\small
\setlength{\tabcolsep}{4pt}
\renewcommand{\arraystretch}{1.1}
\begin{tabular}{llccccccc}
\toprule
\textbf{Setting} & \textbf{Method} & \textbf{\#Params} & \textbf{Epochs} & \textbf{Steps} & \textbf{IS $\uparrow$} & \textbf{FID $\downarrow$} & \textbf{Prec. $\uparrow$} & \textbf{Rec. $\uparrow$} \\
\midrule
\multirow{5}{*}{Training-based} & DiT-XL/2 \citep{peebles2023scalable} & 675M & 1400 & 250 & 278.2 & 2.27 & 0.83 & 0.57 \\
& SiT-XL/2 \citep{ma2024sit} & 675M & 1400 & 250 & 270.3 & 2.06 & 0.82 & 0.59 \\
& LightningDiT \citep{yao2025reconstruction} & 675M & 800 & 125 & 295.3 & 1.35 & 0.79 & 0.65 \\
& MDTv2 \citep{gao2023masked} & 675M & 1080 & 250 & 314.7 & 1.58 & 0.79 & 0.65 \\
& REPA \citep{yu2025representation} & 675M & 800 & 250 & 305.7 & 1.42 & 0.80 & 0.65 \\
\midrule
\textbf{Inference-time (Ours)} & SADrift (w.\ SiT) & 675M & 0 & 20 & 259.4 & 2.00 & 0.81 & 0.60 \\
\bottomrule
\end{tabular}
\end{table}

\subsection{Component analysis and sensitivity}
\label{subsec:exp_components} 
Table~\ref{tab:component_main} isolates the contributions of the directed history drift $\vect{r}_i$ and calibrated stochastic refinement
$\nu_i\boldsymbol{\xi}_i$ at 10 steps. Without the history drift, FID remains close to the base solver ($3.24$ vs.\ $3.25$ for Heun2; $8.57$
vs.\ $8.45$ for Euler), consistent with our analysis that isotropic noise alone cannot generally restore the missing covariance. In contrast, the deterministic history correction alone captures most of
the FID reduction ($3.25\to 2.23$ for Heun2; $8.45\to 4.72$ for Euler). Once calibrated Gaussian fluctuations are restored, FID improves
slightly further ($2.20$ and $4.71$), with minor trade-offs in IS, sFID, and recall on Heun2 and slight shifts in sFID and recall on Euler (Table~\ref{tab:component_full}). Thus, under this 10-step guided setting, the directed history correction drives most of the observed
FID gain, while the stochastic branch offers a smaller incremental
reduction. 

\begin{table}[htbp]
\vspace{-0.15cm}
\centering
\caption{Component ablations at 10 steps ($1+\lambda=1.70$, 50K samples, fixed seed). Full metrics and the variant with uniform feature weights appear in Table~\ref{tab:component_full}.}
\label{tab:component_main}
\small
\setlength{\tabcolsep}{4pt}
\renewcommand{\arraystretch}{1.1}
\begin{tabular}{lcccc}
\toprule
& \multicolumn{2}{c}{\textbf{Heun2}}
& \multicolumn{2}{c}{\textbf{Euler}} \\
\cmidrule(lr){2-3}\cmidrule(lr){4-5}
\textbf{Variant}
& \textbf{FID $\downarrow$}
& \textbf{sFID $\downarrow$}
& \textbf{FID $\downarrow$}
& \textbf{sFID $\downarrow$} \\
\midrule
\rowcolor{gray!10}
Base solver & 3.25 & 6.57 & 8.45 & 8.83 \\
Without history drift & 3.24 & 6.62 & 8.57 & 8.83 \\
Without stochastic noise & 2.23 & 4.75 & 4.72 & 5.69 \\
Full (SADrift) & 2.20 & 4.79 & 4.71 & 5.70 \\
\bottomrule
\end{tabular}
\end{table}

Our ablations show consistent FID gains across the tested correction
scales and low sensitivity to $\beta$. With adapted DPM-Solver++, every tested positive scale
improves FID over the base solver across 5, 10, and 20 steps 
(Table~\ref{tab:dpm_sweep}). Across $\beta\in[0.50,0.99]$ in a 10-NFE Euler ablation, FID
shifts by only $0.16$, with $\beta=0.90$ within $0.05$ of the
best value (Table~\ref{tab:beta_sweep}).

\subsection{Video generation}
\label{subsec:exp_video} 
Beyond image synthesis, we apply SADrift to 4-NFE
TurboDiffusion~\citep{zhang2025turbodiffusion} on
Wan2.1-1.3B~\citep{wan2025wan}. Qualitatively, SADrift preserves global
scene layout while reducing frame-to-frame flicker
(Figure~\ref{fig:results_4nfe}). On VBench~\citep{huang2024vbench}
(Figure~\ref{fig:vbench_results}), it improves temporal stability by
raising the temporal flickering, subject consistency, and background
consistency scores, 
alongside gains in human action and appearance style, with a negligible
drop in dynamic degree ($0.831\to 0.828$).

\section{Conclusion}
\label{sec:conclusion}

We proposed SADrift, an inference-time framework that couples
velocity-history drift with response-calibrated Gaussian refinement
via a local Ornstein--Uhlenbeck transition. For linear flow matching,
we linked the finite-step covariance deficit of Euler sampling to
trajectory acceleration and characterized the leading local error
under stochastic history and clipping bias. Empirically, SADrift substantially improves few-step ImageNet-256
generation across Euler, Heun2, and DPM-Solver++ (reaching FID $2.00$
in 20 Heun2 steps, surpassing the 250-step SiT-XL/2 benchmark of
$2.06$) and enhances temporal consistency in few-step video generation
on Wan2.1-1.3B.

\paragraph{Limitations and broader impact.}
Our theory covers unguided linear FM and local Euler steps; formal
guarantees under CFG and higher-order solvers remain open. Sample
quality depends on the pretrained velocity field, and  sampling uses
auxiliary memory for history and perturbations. Faster synthesis improves accessibility, yet may also facilitate the creation of misleading synthetic media. 

\begin{ack}
This work was supported in part by grants from the National Natural
Science Foundation of China (52539005), the China Scholarship Council
(202306150167), the fundamental research program of Guangdong, China
(2023A1515011281), the Guangdong Basic and Applied Basic Research
Foundation (24202107190000687), and the Foshan Science and Technology
Research Project (2220001018608).
We also thank Xiaomi Technology Group for providing resources for this
research. The authors declare no competing interests.
\end{ack}

\bibliographystyle{nips}
\bibliography{conf}

\clearpage
\appendix
\section{Conditional moments and the corrective drift}
\label{app:moment_proofs}
Proposition~\ref{prop:covariance_deficit} requires only finite second
moments, with the convex inequality valid whenever both expectations
exist. For the differential identities below, we work on intervals where
the densities and conditional moments are smooth, assume sufficient
integrability to interchange differentiation and integration, and assume
that boundary terms vanish in each integration by parts.

\begin{proof}[Proof of Proposition~\ref{prop:covariance_deficit}]
The paired interpolation $\vect{x}_{t+h}=\vect{x}_t+h\vect{u}$ implies
$\vect{y}=\E[\vect{x}_{t+h}\mid\vect{x}_t]$. Conditional Jensen's inequality gives the convex inequality, and
taking expectations establishes equality of the means. Moreover,
$\Cov(\vect{x}_{t+h}\mid\vect{x}_t)=h^2\mat{C}(\vect{x}_t,t)$, so the
law of total covariance gives 
\begin{equation*}
 \Cov(\vect{x}_{t+h})=\Cov(\vect{y})+h^2\E[\mat{C}(\vect{x}_t,t)],
\end{equation*}
where the covariance deficit is positive semidefinite and vanishes
precisely when $\E\|\vect{u}-\E[\vect{u}\mid\vect{x}_t]\|^2=0$.
At $t=0$, independence yields
$\vect{v}(\boldsymbol{\epsilon},0)=\E[\vect{x}_{\mathrm{data}}]-\boldsymbol{\epsilon}$,
which establishes the one-step example.
\end{proof}

\begin{proof}[Derivation of Eqs.~\eqref{eq:velocity_moment}--\eqref{eq:weak_current}]
Let $p_t(\vect{x},\vect{u})$ be the joint density of the paired state
and velocity. Because the paired velocity is constant along each path,
\begin{equation*}
 \partial_t p_t(\vect{x},\vect{u})
 +\nabla_{\vect{x}}\cdot[\vect{u}p_t(\vect{x},\vect{u})]=0.
\end{equation*}
Integrating over $\vect{u}$ yields the continuity equation, whereas
multiplying by $\vect{u}$ before integrating gives
\begin{equation*}
 \partial_t(p_t\vect{v})
 +\nabla_{\vect{x}}\cdot
    \bigl(p_t\E[\vect{u}\vect{u}^\top\mid\vect{x}_t=\vect{x}]\bigr)=\zero.
\end{equation*}
Substituting $\E[\vect{u}\vect{u}^\top\mid\vect{x}_t=\vect{x}]
=\vect{v}\vect{v}^\top+\mat{C}$ and canceling the terms multiplying
$\vect{v}$ via the continuity equation yields
$p_t\vect{a}=-\nabla\cdot(p_t\mat{C})$. Integrating by parts
componentwise then gives Eq.~\eqref{eq:weak_current}:
\begin{align*}
 \int p_t\nabla\varphi^\top\vect{a}\,\dd\vect{x}
 &=-\sum_{k,j}\int\partial_{x_k}\varphi\,
          \partial_{x_j}(p_tC_{kj})\,\dd\vect{x}\\
 &=\sum_{k,j}\int p_tC_{kj}\partial_{x_jx_k}\varphi\,\dd\vect{x}.
\end{align*}
\end{proof}

Applying Eq.~\eqref{eq:weak_current} to linear test functions gives
$\E[\vect{a}(\vect{x}_t,t)]=\zero$, so that
$\Cov(\vect{x}_t,\vect{a}(\vect{x}_t,t))
=\E[\vect{x}_t\vect{a}(\vect{x}_t,t)^\top]$.
Integrating $x_k p_t a_j=-x_k(\nabla\cdot(p_t\mat{C}))_j$ by parts
yields $\E[x_{t,k}a_j(\vect{x}_t,t)]=\E[C_{jk}(\vect{x}_t,t)]$, and
symmetry of $\mat{C}$ completes Eq.~\eqref{eq:acceleration_covariance}.

\begin{proof}[Derivation of Eq.~\eqref{eq:euler_weak_deficit}]
Assume $\varphi\in C_b^3(\R^D)$ and $\E\|\vect{u}\|^3<\infty$, and
expand $\varphi(\vect{x}_t+h\vect{u})$ and
$\varphi(\vect{x}_t+h\vect{v}(\vect{x}_t,t))$ around $\vect{x}_t$.
The first-order terms share the same expectation by conditional
averaging, leaving the quadratic difference
\begin{equation*}
 \frac{h^2}{2}\E\!\left[
  \bigl(\E[\vect{u}\vect{u}^{\top}\mid\vect{x}_t]
        -\vect{v}\vect{v}^{\top}\bigr):\nabla^2\varphi(\vect{x}_t)\right]
 =\frac{h^2}{2}\E[\mat{C}:\nabla^2\varphi(\vect{x}_t)].
\end{equation*}
The boundedness of $\nabla^3\varphi$ and conditional Jensen's inequality
($\E\|\vect{v}\|^3\leq\E\|\vect{u}\|^3$) bound the cubic remainder by
$\mathcal{O}(h^3)$.
\end{proof}

\paragraph{Score, flow, and bridge identities.}
For a scalar diffusion coefficient depending only on time, the
Fokker--Planck equation reads
$\partial_t p_t=-\nabla\cdot(p_t\vect{b})+g^2\Delta p_t/2$,
where $\Delta=\nabla\cdot\nabla$ is the spatial Laplacian; substituting
$p_t\vect{s}=\nabla p_t$ and Eq.~\eqref{eq:score_flow_relation} recovers
Eq.~\eqref{eq:continuity}. For the independent Gaussian interpolation,
writing
$\boldsymbol{\mu}(\vect{x},t)=\E[\vect{x}_{\mathrm{data}}\mid\vect{x}_t=\vect{x}]$
and differentiating the Gaussian conditional density
$p_{t|1}(\vect{x}\mid\vect{y})=\mathcal{N}(t\vect{y},(1-t)^2\Id)$
inside $p_t(\vect{x})=\int p_{t|1}(\vect{x}\mid\vect{y})\,p_{\mathrm{data}}(\vect{y})\,\dd\vect{y}$
yields Eq.~\eqref{eq:fm_score_identity}:
\begin{equation*}
 \vect{s}(\vect{x},t)=
 -\frac{\vect{x}-t\boldsymbol{\mu}(\vect{x},t)}{(1-t)^2},
 \qquad \boldsymbol{\mu}(\vect{x},t)=\vect{x}+(1-t)\vect{v}(\vect{x},t).
\end{equation*}

For $0<t<1$ and a positive smooth transition density of the reference
diffusion, the bridge function
$h_{\vect{y}}(\vect{x},t)=q_{1|t}(\vect{y}\mid\vect{x})$ satisfies
$(\partial_t+\mathcal{L}_t)h_{\vect{y}}=0$, where
$\mathcal{L}_t f=\vect{b}^{\top}\nabla f+g^2\Delta f/2$.
By the product rule, the transformed generator
$\mathcal{L}_t^{(\vect{y})} f=h_{\vect{y}}^{-1}[\mathcal{L}_t(h_{\vect{y}}f)-f\mathcal{L}_t h_{\vect{y}}]$
has drift $\vect{b}+g^2\nabla\log h_{\vect{y}}$. Reweighting the
initial law by $h_{\vect{y}}(\vect{x},0)/p_1(\vect{y})$ produces the
marginal density $p_t h_{\vect{y}}/p_1(\vect{y})$, whose logarithmic
gradient combined with Eq.~\eqref{eq:score_flow_relation} yields
Eq.~\eqref{eq:bridge_score_flow}.

\paragraph{Canonical linear-FM SDE and Doob velocity.}
In reverse time $\tau=1-t\in[0,1)$, consider the linear Gaussian SDE
\begin{equation*}
 \dd\tilde{\vect{x}}_\tau
 =-\frac{1}{1-\tau}\tilde{\vect{x}}_\tau\,\dd\tau
  +\sqrt{\frac{2\tau}{1-\tau}}\,\dd\tilde{\vect{w}}_\tau,
 \qquad \tilde{\vect{x}}_0=\vect{x}_{\mathrm{data}}\sim p_{\mathrm{data}}.
\end{equation*}
Solving the linear mean and variance ODEs conditioned on
$\tilde{\vect{x}}_0=\vect{y}$ gives
$\E[\tilde{\vect{x}}_\tau\mid\tilde{\vect{x}}_0=\vect{y}]=(1-\tau)\vect{y}$
and
$\Cov(\tilde{\vect{x}}_\tau\mid\tilde{\vect{x}}_0=\vect{y})=\tau^2\Id$,
so $\tilde{\vect{x}}_{1-t}\mid(\tilde{\vect{x}}_0=\vect{y})\sim
\mathcal{N}(t\vect{y},(1-t)^2\Id)=p_{t|1}(\cdot\mid\vect{y})$.
Hence $(\tilde{\vect{x}}_{1-t},\tilde{\vect{x}}_0)$ has the same joint
law as $(\vect{x}_t,\vect{x}_{\mathrm{data}})$ in
Eq.~\eqref{eq:population_path}. By time reversal on $0<t<1$
\citep{anderson1982reverse}, the generative SDE
\begin{equation*}
 \dd\vect{x}_t
 =\left[\frac{1}{t}\vect{x}_t
        +\frac{2(1-t)}{t}\vect{s}(\vect{x}_t,t)\right]\dd t
  +\sqrt{\frac{2(1-t)}{t}}\,\dd\vect{w}_t
\end{equation*}
shares the path measure of $(\tilde{\vect{x}}_{1-t})$ and therefore
satisfies $q_{1|t}(\vect{y}\mid\vect{x})=p_{1|t}(\vect{y}\mid\vect{x})$.
Its diffusion coefficient is $g(t)^2=2(1-t)/t$, and substituting
Eq.~\eqref{eq:fm_score_identity} into Eq.~\eqref{eq:score_flow_relation}
confirms that its probability-flow velocity is
\begin{equation*}
 \vect{b}(\vect{x},t)-\frac{g(t)^2}{2}\vect{s}(\vect{x},t)
 =\frac{1}{t}\vect{x}
  +\frac{1-t}{t}\cdot\frac{t\vect{v}(\vect{x},t)-\vect{x}}{1-t}
 =\vect{v}(\vect{x},t).
\end{equation*}
For $h_{\vect{y}}(\vect{x},t)=q_{1|t}(\vect{y}\mid\vect{x})
=p_{t|1}(\vect{x}\mid\vect{y})p_1(\vect{y})/p_t(\vect{x})$, taking the
spatial logarithmic gradient yields
\begin{align*}
 \nabla_{\vect{x}}\log h_{\vect{y}}(\vect{x},t)
 &=-\frac{\vect{x}-t\vect{y}}{(1-t)^2}
   -\frac{t\vect{v}(\vect{x},t)-\vect{x}}{1-t} \\
 &=\frac{t}{1-t}\left(\frac{\vect{y}-\vect{x}}{1-t}-\vect{v}(\vect{x},t)\right)
  =\frac{t}{1-t}\bigl(\vect{u}(\vect{x},\vect{y},t)-\vect{v}(\vect{x},t)\bigr),
\end{align*}
and substituting this expression with $g(t)^2=2(1-t)/t$ into
Eq.~\eqref{eq:bridge_score_flow} gives
$\vect{v}^{(\vect{y})}(\vect{x},t)=\vect{u}(\vect{x},\vect{y},t)$, proving
Eq.~\eqref{eq:doob_bridge_score}. Since
$\int\nabla_{\vect{x}}q_{1|t}(\vect{y}\mid\vect{x})\,\dd\vect{y}
=\nabla_{\vect{x}}1=\zero$, the Doob score has zero conditional mean
given $\vect{x}_t=\vect{x}$, so its conditional covariance equals the
posterior Fisher information matrix
$\E[\nabla_{\vect{x}}\log h_{\vect{y}}(\nabla_{\vect{x}}\log h_{\vect{y}})^\top\mid\vect{x}_t=\vect{x}]$,
establishing Eq.~\eqref{eq:doob_covariance_fisher}.

\begin{proof}[Proof of Eq.~\eqref{eq:velocity_covariance_jacobian} via the Doob bridge score]
For $0<t<1$, write
$\vect{v}(\vect{x},t)=\int\vect{u}(\vect{x},\vect{y},t)\,h_{\vect{y}}(\vect{x},t)\,\dd\vect{y}$
with $\vect{u}(\vect{x},\vect{y},t)=(\vect{y}-\vect{x})/(1-t)$ and
$h_{\vect{y}}(\vect{x},t)=q_{1|t}(\vect{y}\mid\vect{x})$.
Differentiating under the integral sign with
$(\mat{J}_{\vect{v}})_{kj}=\partial_{x_j}v_k$ gives
\begin{align*}
 \mat{J}_{\vect{v}}(\vect{x},t)
 &=\int\bigl(\partial_{\vect{x}}\vect{u}(\vect{x},\vect{y},t)\bigr)
       h_{\vect{y}}(\vect{x},t)\,\dd\vect{y} \\
 &\quad +\int\vect{u}(\vect{x},\vect{y},t)
       \bigl(\nabla_{\vect{x}}\log h_{\vect{y}}(\vect{x},t)\bigr)^\top
       h_{\vect{y}}(\vect{x},t)\,\dd\vect{y}.
\end{align*}
Using $\partial_{\vect{x}}\vect{u}(\vect{x},\vect{y},t)=-\frac{1}{1-t}\Id$
and Eq.~\eqref{eq:doob_bridge_score}, we obtain
\begin{align*}
 \mat{J}_{\vect{v}}(\vect{x},t)
 &=-\frac{1}{1-t}\Id
   +\frac{t}{1-t}\E\bigl[\vect{u}(\vect{u}-\vect{v}(\vect{x},t))^\top
                         \mid\vect{x}_t=\vect{x}\bigr] \\
 &=-\frac{1}{1-t}\Id+\frac{t}{1-t}\mat{C}(\vect{x},t),
\end{align*}
and multiplying by $1-t$ yields
$t\mat{C}(\vect{x},t)=\Id+(1-t)\mat{J}_{\vect{v}}(\vect{x},t)$.
\end{proof}

\section{History along the stochastic sampling trajectory}
\label{app:history}
To analyze the history estimator along the actual sampling trajectory,
we decompose each velocity increment into its trajectory-acceleration and noise-response components, which leads to
Proposition~\ref{prop:stochastic_history}.

\phantomsection
\paragraph{Noise-scale stabilization.}
\label{app:noise_settings}
We use fixed positive clipping bounds:
\begin{equation*}
 \operatorname{clip}(s)=\min\{c_{\max},\max\{c_{\min},s\}\},
 \qquad 0<c_{\min}<c_{\max}<\infty.
\end{equation*}
The fixed initial scale satisfies $\hat{c}_0\in[c_{\min},c_{\max}]$,
with $c_{\min}$ chosen as a small positive constant to prevent division
by zero in Eq.~\eqref{eq:noise_feedback} and $c_{\max}$ as a moderate
upper bound to control perturbation variance uniformly over the grid.
Exact implementation constants and optional variants are documented in
the code repository.

\paragraph{Regularity and moment conditions.}
For the asymptotic error analysis ($h\to0$) with Euler base proposals,
assume that the evaluated field is jointly $C^3$ in state and time and
globally Lipschitz in the state uniformly in time, with at most linear
growth in its time derivative and polynomial growth in its derivatives
through order three. Assume further that $\vect{x}_0$ has finite moments
of all orders, the grid satisfies $\rho h\leq h_i\leq h$ for a fixed
$\rho>0$, and $\beta,\lambda,\kappa,c_{\min},c_{\max}$ remain fixed as
$h\to0$.

The arguments below apply to both the population and learned fields;
within this section, we write $\vect{v}$ and $\vect{a}$ for the
evaluated field and its trajectory acceleration, and denote
$\|\vect{z}\|_{L^p}=(\E\|\vect{z}\|^p)^{1/p}$. Throughout, $K$ denotes a
positive constant that may vary from line to line and is independent of
$h$ and $i$ (for fixed dimension, time horizon, and $\rho$).

\begin{proposition}[History accuracy under stochastic feedback]
\label{prop:stochastic_history}
For the given field, set
$\vect{e}_i=\hat{\vect{a}}_i-\vect{a}(\vect{x}_i,t_i)$.
Under the stated regularity conditions, for every globally Lipschitz
vector test function $\boldsymbol{\psi}$ and $1\leq i<N$,
\begin{equation}
 \bigl|\E[\vect{e}_i^\top\boldsymbol{\psi}(\vect{x}_i)]\bigr|
 \leq K_{\psi}h,\qquad
 \|\Sym\Cov(\vect{x}_i,\vect{e}_i)\|_F\leq Kh,
 \label{eq:stochastic_history_bound}
\end{equation}
where $\Sym\mat{B}=(\mat{B}+\mat{B}^{\top})/2$ is the symmetric part
of $\mat{B}$, and the constants are independent of $h$ and $i$.
\end{proposition}

Although the noise responses in past velocity increments form a weighted
sum of martingale differences that remain in the history estimate, their
expected inner product with any Lipschitz function of the current state
is $\mathcal{O}(h)$, which is the exact error entering the local weak
expansion when $\hat{\vect{a}}_i$ replaces $\vect{a}(\vect{x}_i,t_i)$.

\paragraph{Moment bounds for the sampling update.}
The clipping bounds and Eq.~\eqref{eq:ou_coefficients} give
$h_i\sqrt{(1-\lambda)c_{\min}}\leq\nu_i\leq h_i\sqrt{c_{\max}}$,
ensuring that every probe denominator is strictly positive. For any
fixed $p\geq1$, write $X_i=\|\vect{x}_i\|_{L^p}$ and
$D_i=\|\vect{d}_i\|_{L^p}$. Because $\ell_i\geq\rho h$ for $i\geq1$,
linear growth of the field, the boundedness of $\nu_i$, and the
independence of each Gaussian draw from $\mathcal{H}_i$ yield the
coupled recursions
\begin{equation*}
 X_{i+1}\leq(1+Kh)X_i+Kh+KhD_i,\qquad
 D_{i+1}\leq(\beta+Kh)D_i+Kh(1+X_i).
\end{equation*}
Adding the two inequalities gives
$X_{i+1}+D_{i+1}\leq(1+2Kh)(X_i+D_i)+2Kh$ (since $\beta<1$), so the
discrete Gr\"onwall inequality implies $\sup_i X_i\leq K_p$.
Substituting this bound back into the $D_i$ recursion with
$\beta+Kh<1$ (for sufficiently small $h$) then yields
$\sup_i D_i\leq K_ph$, and hence
\begin{equation*}
 \sup_i X_i\leq K_p,\quad
 \sup_i D_i\leq K_ph,\quad
 \sup_i\|\hat{\vect{a}}_i\|_{L^p}\leq K_p,\quad
 \|\vect{x}_{i+1}-\vect{x}_i\|_{L^p}\leq Kh_i.
\end{equation*}

\begin{proof}[Proof of Proposition~\ref{prop:stochastic_history}]
Taylor expansion of the evaluated velocity along one sampling step
gives
\begin{equation}
 \vect{v}_{j+1}-\vect{v}_j
 =h_j\vect{a}(\vect{x}_j,t_j)
  +\nu_j\mat{J}_{\vect{v}}(\vect{x}_j,t_j)\boldsymbol{\xi}_j
  +\boldsymbol{\rho}_j,\qquad
 \|\boldsymbol{\rho}_j\|_{L^2}\leq Kh_j^2.
 \label{eq:stochastic_velocity_increment}
\end{equation}
Here both the directed OU displacement and the quadratic Taylor terms
have $L^p$ norms of order $h_j^2$, because the state increment
satisfies $\|\vect{x}_{j+1}-\vect{x}_j\|_{L^p}\leq Kh_j$ and the
derivatives have polynomial growth.

Using $\ell_i=\sum_{j<i}\beta^{i-1-j}h_j$ in the exact history kernel
yields
\begin{equation*}
 \hat{\vect{a}}_i-\vect{a}(\vect{x}_i,t_i)
 =\frac{1}{\ell_i}\sum_{j<i}\beta^{i-1-j}
       \nu_j\mat{J}_{\vect{v}}(\vect{x}_j,t_j)\boldsymbol{\xi}_j
       +\boldsymbol{\rho}_i^{\mathrm{hist}}.
\end{equation*}
By smoothness, polynomial growth, and the increment bounds,
$\|\vect{a}(\vect{x}_j,t_j)-\vect{a}(\vect{x}_i,t_i)\|_{L^2}
\leq K(i-j)h$; summing the acceleration differences and Taylor
remainders against the exponentially decaying weights (with
$\sum_{k\geq0}(k+1)\beta^k<\infty$ and $\ell_i\geq\rho h$) yields
$\|\boldsymbol{\rho}_i^{\mathrm{hist}}\|_{L^2}\leq Kh$.

For each $j<i$, the coefficient
$\nu_j\mat{J}_{\vect{v}}(\vect{x}_j,t_j)$ is
$\mathcal{H}_j$-measurable and $\boldsymbol{\xi}_j$ is independent, so
its inner product with $\boldsymbol{\psi}(\vect{x}_j)$ has zero
expectation. Subtracting $\boldsymbol{\psi}(\vect{x}_j)$ inside the
expectation and applying Cauchy--Schwarz together with Lipschitz
continuity gives
\begin{equation*}
 \frac{1}{\ell_i}\sum_{j<i}\beta^{i-1-j}
 \|\nu_j\mat{J}_{\vect{v}}(\vect{x}_j,t_j)\boldsymbol{\xi}_j\|_{L^2}
 \|\boldsymbol{\psi}(\vect{x}_i)-\boldsymbol{\psi}(\vect{x}_j)\|_{L^2}
 \leq K_{\psi}h.
\end{equation*}
Combining this estimate with the bound on
$\boldsymbol{\rho}_i^{\mathrm{hist}}$ (paired with
$\boldsymbol{\psi}(\vect{x}_i)$, which has finite second moment)
proves the first inequality in Eq.~\eqref{eq:stochastic_history_bound}.
Taking constant vectors and coordinate-linear maps
$\boldsymbol{\psi}(\vect{x})=x_k\vect{e}_m$ then controls both the mean
of $\vect{e}_i$ and every entry of $\Cov(\vect{x}_i,\vect{e}_i)$,
establishing the second bound.
\end{proof}

\paragraph{Relation to smooth-history approximation.}
On a smooth deterministic velocity trajectory, the normalized history
admits an explicit Taylor bound.
\begin{lemma}[Approximation by normalized smooth history]
\label{lemma:history_acceleration}
Suppose $i\geq1$, $\vect{v}_j=\vect{g}(t_j)$, and
$\|\vect{g}''(s)\|\leq K$ over $[t_0,t_i]$. With the prior EMA weights
$\omega_{i0}=\beta^{i-1}$ and $\omega_{ij}=(1-\beta)\beta^{i-1-j}$
($1\leq j<i$),
\begin{equation}
 \|\hat{\vect{a}}_i-\vect{g}'(t_i)\|
 \leq\frac{K}{2\ell_i}\sum_{j<i}\omega_{ij}(t_i-t_j)^2.
 \label{eq:history_bound}
\end{equation}
On a uniform grid, the bound is at most $Kh(1+\beta)/(2(1-\beta))$.
\end{lemma}
\begin{proof}
The weights satisfy $\sum_{j<i}\omega_{ij}=1$ and
$\ell_i=\sum_{j<i}\omega_{ij}(t_i-t_j)$, so expanding $\vect{g}(t_j)$
about $t_i$ gives Eq.~\eqref{eq:history_bound}. On a uniform grid, the tail weight at lags of at least $k$ steps is $\beta^{k-1}$, giving 
\begin{equation*}
 \frac{\sum_{j<i}\omega_{ij}(t_i-t_j)^2}{\ell_i}
 =h\frac{\sum_{k=1}^{i}(2k-1)\beta^{k-1}}
          {\sum_{k=1}^{i}\beta^{k-1}}
 \leq h\frac{1+\beta}{1-\beta},
\end{equation*}
since $2k-1$ is increasing in $k$ and the truncated geometrically
weighted average is bounded above by its infinite-horizon limit.
\end{proof}

\section{Noise calibration and local distributional correction}
\label{app:local_proof}
We analyze one corrected step from the state produced by the preceding
numerical updates. To apply the population moment identities to this
state, we first bound the distributional discrepancy between the
numerical iterate and the exact FM marginal, and then use this bound
to prove Theorem~\ref{thm:local_distribution}.

\paragraph{Exact OU transition.}
For $0\leq i<N-1$, conditional on $\mathcal{H}_i$, the local
coefficients are fixed and the integrating-factor solution of
Eq.~\eqref{eq:memory_ou} is
\begin{equation*}
 \vect{z}_i(h_i)=b_i\vect{r}_i+
 \sqrt{h_i}\sigma_i\int_0^{h_i}
       \mathrm{e}^{-\kappa(h_i-s)}\,\dd\vect{w}_i(s),
\end{equation*}
whose stochastic term is zero-mean Gaussian with covariance
\begin{equation*}
 h_i\sigma_i^2\int_0^{h_i}\mathrm{e}^{-2\kappa s}\,\dd s\,\Id
 =\frac{h_i\sigma_i^2}{2\kappa}(1-\mathrm{e}^{-2\kappa h_i})\Id
 =\nu_i^2\Id.
\end{equation*}
Substituting Eq.~\eqref{eq:ou_parameters} recovers the transition in
Eq.~\eqref{eq:sadrift_update} with per-coordinate variance $\nu_i^2$
and conditional second moment~\eqref{eq:ou_second_moment}, where
$b_i\leq h_i$ and $\alpha_i=\lambda+\mathcal{O}(h_i)$.

To evaluate the mean calibrated noise scale under the population field,
we condition on $\mathcal{H}_{i-1}$, which fixes $\vect{m}_i$ and
$\nu_{i-1}$ while leaving $\vect{x}_i$ affine in the independent draw
$\boldsymbol{\xi}_{i-1}$. Applying Gaussian integration by parts
together with Eq.~\eqref{eq:velocity_covariance_jacobian} yields the
following calibration identity.

\begin{proposition}[Noise-response calibration]
\label{prop:noise_calibration}
With $\vect{v}_\theta=\vect{v}$ and $1\leq i<N$, the unclipped probe in
Eq.~\eqref{eq:noise_feedback} satisfies
\begin{equation}
 \E[\tilde{c}_i\mid\mathcal{H}_{i-1}]
 =\frac{1}{D}\E[\operatorname{tr}\mat{C}(\vect{x}_i,t_i)\mid\mathcal{H}_{i-1}],
 \label{eq:unbiased_calibration}
\end{equation}
where expectations are taken under the sampling distribution generated
by Algorithm~\ref{alg:sadrift}. The probe therefore targets the
expected covariance scale of the states reached by the sampler.
\end{proposition}

\begin{proof}[Proof of Proposition~\ref{prop:noise_calibration}]
Conditional on $\mathcal{H}_{i-1}$, the prior memory $\vect{m}_i$ is
fixed and $\vect{x}_i$ is affine in $\boldsymbol{\xi}_{i-1}$ with
derivative $\nu_{i-1}\Id$. Gaussian integration by parts gives
\begin{equation*}
 \E\!\left[\frac{(\vect{v}(\vect{x}_i,t_i)-\vect{m}_i)^\top
               \boldsymbol{\xi}_{i-1}}{\nu_{i-1}}
               \,\middle|\,\mathcal{H}_{i-1}\right]
 =\E[\operatorname{tr}\mat{J}_{\vect{v}}(\vect{x}_i,t_i)
               \mid\mathcal{H}_{i-1}],
\end{equation*}
and combining this identity with
Eq.~\eqref{eq:velocity_covariance_jacobian} proves
Eq.~\eqref{eq:unbiased_calibration}.
\end{proof}

The same integration-by-parts argument yields a weighted identity: for
any smooth scalar function $f$ satisfying the corresponding
integrability and vanishing-boundary conditions,
\begin{equation}
 \E[(\tilde{c}_i-c(\vect{x}_i,t_i))f(\vect{x}_i)]
 =\frac{1-t_i}{Dt_i}\E[\vect{d}_i^\top\nabla f(\vect{x}_i)],
 \label{eq:weighted_calibration}
\end{equation}
where $c(\vect{x},t)$ is given by
Eq.~\eqref{eq:isotropic_covariance_target}. The right-hand side is
$\mathcal{O}(h/t_i)$ whenever $\nabla f$ is bounded and vanishes at
$f\equiv1$, recovering Eq.~\eqref{eq:unbiased_calibration}; clipping
shifts the resulting expectation by $\varepsilon_i$ in
Eq.~\eqref{eq:calibration_bias}.

\paragraph{Distribution along the sampling trajectory.}
In addition to the conditions in Appendix~\ref{app:history}, assume
that the population field generates a global ODE flow $\Phi$, that
$\mat{C}$, $\vect{a}$, and their state derivatives through order two
have polynomial growth uniformly in time, and that the moment
identities of Appendix~\ref{app:moment_proofs} hold with vanishing
boundary terms. We consider test functions $f$ whose state derivatives
through order two have polynomial growth such that the compositions
$u(\vect{x},t)=f(\Phi_{t,t_i}(\vect{x}))$ satisfy the same bounds
uniformly over $0\leq t\leq t_i\leq1$; these sufficient conditions
include smooth linear population fields with full-rank Gaussian data.

For every such test function $f$ and grid index $0\leq i\leq N$, the
numerical sampler satisfies
\begin{equation}
 \bigl|\E[f(\vect{x}_i)]-\E_{p_{t_i}}[f]\bigr|=\mathcal{O}(h).
 \label{eq:incoming_weak_error}
\end{equation}
Indeed, for a fixed comparison time $t_i$, the composition
$u(\vect{x},t)=f(\Phi_{t,t_i}(\vect{x}))$ ($0\leq t\leq t_i$)
satisfies the transport equation
$\partial_t u+\nabla u^\top\vect{v}=0$ with $u(\vect{x},t_i)=f(\vect{x})$. 
For step $j$, we condition on $\mathcal{H}_j$, average over the
independent Gaussian draw $\boldsymbol{\xi}_j$, and expand $u$ in
a Taylor series to cancel the first-order transport term; because the history
correction has $L^2$ norm of order $h_j^2$ and the noise has zero
conditional mean and second moment of order $h_j^2$, each step incurs
an expected local error of $\mathcal{O}(h_j^2)$. Summing over $j<i$
with $\sum_{j<i} h_j^2\leq h$ proves Eq.~\eqref{eq:incoming_weak_error}.

Applying Eq.~\eqref{eq:incoming_weak_error} to the population
identities under $p_{t_i}$ yields
\begin{equation*}
 \E[\vect{a}(\vect{x}_i,t_i)]=\mathcal{O}(h),\qquad
 \Sym\Cov(\vect{x}_i,\vect{a}(\vect{x}_i,t_i))
     =\bar{\mat{C}}_i+\mathcal{O}(h),
\end{equation*}
so both the moment identities and Eq.~\eqref{eq:weak_current} hold
under the numerical input distribution up to $\mathcal{O}(h)$.

\begin{proof}[Proof of Theorem~\ref{thm:local_distribution}]
For $1\leq i<N-1$, write $\vect{x}=\vect{x}_i$,
$\vect{v}=\vect{v}(\vect{x}_i,t_i)$,
$\vect{a}=\vect{a}(\vect{x}_i,t_i)$, and $\vect{y}=\vect{x}+h_i\vect{v}$.
The exact ODE step satisfies
$\vect{x}_i^+=\vect{y}+(h_i^2/2)\vect{a}+\mathcal{O}_{L^2}(h_i^3)$,
whereas the SADrift update is
$\vect{x}_{i+1}=\vect{y}+(\alpha_i h_i^2/2)\hat{\vect{a}}_i
+\nu_i\boldsymbol{\xi}_i$.
Expanding $\varphi(\vect{x}_{i+1})$ conditionally over the independent
Gaussian draw and evaluating derivatives at $\vect{x}$ rather than
$\vect{y}$ (at an $\mathcal{O}(h^3)$ cost) gives
\begin{equation*}
 \E[\varphi(\vect{x}_{i+1})]-\E[\varphi(\vect{y})]
 =\frac{h_i^2}{2}\E[
   \alpha_i\hat{\vect{a}}_i^\top\nabla\varphi(\vect{x})
   +(1-\alpha_i)\hat{c}_i\Delta\varphi(\vect{x})]
   +\mathcal{O}(h^3).
\end{equation*}
Applying Proposition~\ref{prop:stochastic_history} with
$\boldsymbol{\psi}=\nabla\varphi$ replaces $\hat{\vect{a}}_i$ by
$\vect{a}$ up to $\mathcal{O}(h^3)$; subtracting from the exact-flow
expansion and invoking the approximate weak identity~\eqref{eq:weak_current} gives
Eq.~\eqref{eq:local_weak_correction}. Taking expectations directly in
the one-step updates, together with the history error mean and
$\E[\vect{a}]=\mathcal{O}(h)$, yields the $\mathcal{O}(h^3)$ mean
error.

Because $\nu_i\boldsymbol{\xi}_i$ has zero mean conditional on
$\mathcal{H}_i$, its cross terms with $\mathcal{H}_i$-measurable
quantities vanish, giving
\begin{equation*}
 \Cov(\vect{x}_{i+1})
 =\Cov(\vect{y})+\alpha_i h_i^2
       \Sym\Cov(\vect{x},\hat{\vect{a}}_i)
       +\E[\nu_i^2]\Id+\mathcal{O}(h^3),
\end{equation*}
compared with
$\Cov(\vect{x}_i^+)=\Cov(\vect{y})+h_i^2\Sym\Cov(\vect{x},\vect{a})
+\mathcal{O}(h^3)$.
By Proposition~\ref{prop:stochastic_history} and
Eq.~\eqref{eq:incoming_weak_error}, both cross-covariances equal
$\bar{\mat{C}}_i+\mathcal{O}(h)$, and substituting
$\E[\nu_i^2]=h_i^2(1-\alpha_i)(\bar{c}_i+\varepsilon_i)$ from
Proposition~\ref{prop:noise_calibration} yields
Eq.~\eqref{eq:local_covariance_correction}.
\end{proof}

\paragraph{Covariance allocation and its calibration condition.}
For any positive semidefinite matrix $\mat{C}$ with
$c=\operatorname{tr}(\mat{C})/D\geq0$, the identity
$\|\mat{C}-s\Id\|_F^2=\|\mat{C}-c\Id\|_F^2+D(s-c)^2$ yields
Eq.~\eqref{eq:isotropic_covariance_target}. Because the trace-free part
of $\bar{\mat{C}}_i$ is orthogonal to $\Id$ under the Frobenius inner
product,
\begin{equation*}
 \|\bar{\mat{C}}_i-(\bar{c}_i+\varepsilon_i)\Id\|_F^2
 =\|\bar{\mat{C}}_i-\bar{c}_i\Id\|_F^2+D\varepsilon_i^2,
\end{equation*}
which is at most $\|\bar{\mat{C}}_i\|_F^2$ whenever
$|\varepsilon_i|\leq\bar{c}_i$; multiplying by $1-\alpha_i<1$ then
strictly reduces the leading local covariance error for any
$\bar{\mat{C}}_i\ne\zero$. Taking the trace of
Eq.~\eqref{eq:local_covariance_correction} further gives
\begin{equation*}
 \operatorname{tr}\!\left[\Cov(\vect{x}_i^+)-\Cov(\vect{x}_{i+1})\right]
 =-Dh_i^2(1-\alpha_i)\varepsilon_i+\mathcal{O}(h^3),
\end{equation*}
so the leading total variance deficit vanishes when $\varepsilon_i=0$
(for one step from the same numerical input, whose accumulated weak
error is bounded by Eq.~\eqref{eq:incoming_weak_error}).

\paragraph{Probe variance, clipping bias, and the finite-step role of damping.}
Under the global Lipschitz assumption from Appendix~\ref{app:history}
(with constant $L$, so the Euclidean operator norm of the evaluated
field's Jacobian satisfies $\|\mat{J}_{\vect{v}}\|_{\mathrm{op}}\leq L$;
the same bound applies directly to a globally $L$-Lipschitz learned
field $\vect{v}_\theta$), we quantify the conditional variance of the
unclipped probe $\tilde{c}_i$.
Conditional on $\mathcal{H}_{i-1}$, write
$\vect{x}_i=\bar{\vect{x}}_i+\nu_{i-1}\boldsymbol{\xi}_{i-1}$ and
$\bar{\vect{d}}_i=\vect{v}(\bar{\vect{x}}_i,t_i)-\vect{m}_i$, where
$\bar{\vect{x}}_i$, $\vect{m}_i$, $\nu_{i-1}$, and $\bar{\vect{d}}_i$
are fixed and $\boldsymbol{\xi}_{i-1}\sim\mathcal{N}(\zero,\Id)$.
For $F(\boldsymbol{\xi})=(\vect{v}(\bar{\vect{x}}_i+\nu_{i-1}\boldsymbol{\xi},t_i)-\vect{m}_i)^\top\boldsymbol{\xi}$,
differentiating yields
$\nabla_{\boldsymbol{\xi}}F(\boldsymbol{\xi})
=\vect{d}_i+\nu_{i-1}\mat{J}_{\vect{v}}(\vect{x}_i,t_i)^\top\boldsymbol{\xi}$.
Using $\|\vect{d}_i-\bar{\vect{d}}_i\|\leq L\nu_{i-1}\|\boldsymbol{\xi}_{i-1}\|$
and applying $\|\vect{p}+\vect{q}\|^2\leq 2\|\vect{p}\|^2+2\|\vect{q}\|^2$
twice gives
\begin{equation*}
 \|\nabla_{\boldsymbol{\xi}}F(\boldsymbol{\xi}_{i-1})\|^2
 \leq 2\|\vect{d}_i\|^2+2L^2\nu_{i-1}^2\|\boldsymbol{\xi}_{i-1}\|^2
 \leq 4\|\bar{\vect{d}}_i\|^2+6L^2\nu_{i-1}^2\|\boldsymbol{\xi}_{i-1}\|^2.
\end{equation*}
Because $F$ has at most quadratic growth and $\nabla_{\boldsymbol{\xi}}F$
has at most linear growth in $\boldsymbol{\xi}$, the Gaussian
Poincar\'e inequality
$\Var(F(\boldsymbol{\xi}_{i-1})\mid\mathcal{H}_{i-1})
\leq\E[\|\nabla_{\boldsymbol{\xi}}F(\boldsymbol{\xi}_{i-1})\|^2\mid\mathcal{H}_{i-1}]$
holds. Using $\E[\|\boldsymbol{\xi}_{i-1}\|^2\mid\mathcal{H}_{i-1}]=D$
and substituting $\nu_{i-1}^2=h_{i-1}^2(1-\alpha_{i-1})\hat{c}_{i-1}$
gives the non-asymptotic conditional variance bound
\begin{equation}
 \Var(\tilde{c}_i\mid\mathcal{H}_{i-1})
 \leq\frac{2(1-t_i)^2}{Dt_i^2}
 \left(\frac{2\|\bar{\vect{d}}_i\|^2/D}{(1-\alpha_{i-1})h_{i-1}^2\hat{c}_{i-1}}
       +3L^2\right).
 \label{eq:probe_variance_bound}
\end{equation}
Equation~\eqref{eq:probe_variance_bound} clarifies three properties of the
calibration mechanism. First, subtracting the prior memory
$\vect{m}_i$ acts as a control variate for the small-step variance bound:
because $\hat{c}_{i-1}\geq c_{\min}$ and the Appendix~\ref{app:history}
moment bounds imply $\E\|\bar{\vect{d}}_i\|^2=\mathcal{O}(h^2)$, the
squared residual cancels the $h_{i-1}^2$ factor in the denominator,
whereas probing the raw velocity $\vect{v}_i$ only yields a larger
$\mathcal{O}(1/(Dh^2))$ variance upper bound.
Second, let $\mu_{i-1}=\E[\tilde{c}_i\mid\mathcal{H}_{i-1}]$; whenever
$\mu_{i-1}\in(c_{\min},c_{\max})$ with boundary margin
$\eta_{i-1}=\min(c_{\max}-\mu_{i-1},\mu_{i-1}-c_{\min})>0$, we have
$|\hat{c}_i-\tilde{c}_i|\leq(|\tilde{c}_i-\mu_{i-1}|-\eta_{i-1})_+$.
Applying $(u-\eta)_+\leq u^2/(4\eta)$ for $u\geq0$ and $\eta>0$ yields
\begin{equation}
 \bigl|\E[\hat{c}_i-\tilde{c}_i\mid\mathcal{H}_{i-1}]\bigr|
 \leq\frac{\Var(\tilde{c}_i\mid\mathcal{H}_{i-1})}{4\eta_{i-1}}.
 \label{eq:clipping_bias_bound}
\end{equation}
Combined with Eq.~\eqref{eq:probe_variance_bound} and
$\hat{c}_{i-1}\geq c_{\min}$, whenever the per-coordinate squared
residual $\|\bar{\vect{d}}_i\|^2/D$ is of order $h_{i-1}^2$, the
upper bound on the conditional clipping bias is of order
$\frac{(1-t_i)^2}{D\,t_i^2\,\eta_{i-1}(1-\alpha_{i-1})}$.
When $\mu_{i-1}$ remains strictly inside $(c_{\min},c_{\max})$ and
$L$, $\|\bar{\vect{d}}_i\|^2/(Dh_{i-1}^2)$, and $\eta_{i-1}^{-1}$ do not
deteriorate with $D$, this upper bound scales as $\mathcal{O}(1/D)$ at
intermediate times $t_i\geq t_{\min}>0$, supporting the error reduction 
condition $|\varepsilon_i|\leq\bar{c}_i$ in high-dimensional latent spaces
(e.g., $D=4096$ for SiT). As $t_i\to0^+$, the $1/t_i^2$ factor reflects the boundary singularity
of the canonical linear-FM bridge ($g(t)^2=2(1-t)/t$), so this
$\mathcal{O}(1/D)$ scaling applies away from $t=0$ (while
Algorithm~\ref{alg:sadrift} uses the fixed scale $\hat{c}_0$ at $t_0=0$). 

Third, Eqs.~\eqref{eq:probe_variance_bound}--\eqref{eq:clipping_bias_bound}
together with finite-step covariance terms motivate using damping
$\alpha_i<1$ in practice rather than the idealized deterministic limit
$\alpha_i\to1$. Under a learned field $\vect{v}_\theta$ with
trajectory acceleration $\vect{a}_\theta$ and Euler base proposal
$\vect{y}_i=\vect{x}_i+h_i\vect{v}_i$, write the total acceleration error as
$\vect{e}_i^{\mathrm{tot}}=\hat{\vect{a}}_i-\vect{a}(\vect{x}_i,t_i)
=(\hat{\vect{a}}_i-\vect{a}_\theta(\vect{x}_i,t_i))
+(\vect{a}_\theta(\vect{x}_i,t_i)-\vect{a}(\vect{x}_i,t_i))$,
combining finite-step history lag and model approximation error.
Because $\boldsymbol{\xi}_i$ is zero-mean and independent of
$\mathcal{H}_i$, expanding the covariance of Eq.~\eqref{eq:sadrift_update}
without dropping higher-order terms yields the exact finite-step
identity
\begin{align}
 \Cov(\vect{x}_{i+1})
 &=\Cov(\vect{y}_i)
   +\alpha_i h_i^2\Sym\Cov(\vect{x}_i,\vect{a}(\vect{x}_i,t_i))
   +\alpha_i h_i^2\Sym\Cov(\vect{x}_i,\vect{e}_i^{\mathrm{tot}})
   \nonumber\\
 &\quad
   +\alpha_i h_i^3\Sym\Cov(\vect{v}_i,\hat{\vect{a}}_i)
   +\frac{\alpha_i^2 h_i^4}{4}\Cov(\hat{\vect{a}}_i)
   +h_i^2(1-\alpha_i)\E[\hat{c}_i]\Id.
 \label{eq:exact_finite_step_covariance}
\end{align}
Whereas the $(1-\alpha_i)$ deficit in Theorem~\ref{thm:local_distribution}
vanishes as $\alpha_i\to1$ only under the exact population field in the
asymptotic limit $h\to0$, Eq.~\eqref{eq:exact_finite_step_covariance}
shows that increasing $\alpha_i$ at finite step sizes amplifies both the
total acceleration error $\vect{e}_i^{\mathrm{tot}}$ and the quadratic
overshoot $\frac{\alpha_i^2 h_i^4}{4}\Cov(\hat{\vect{a}}_i)$, while
sending $(1-\alpha_i)^{-1}\to\infty$ in the next step's probe variance bound (Eq.~\eqref{eq:probe_variance_bound}).  With $\alpha_i\in(0,1)$, the sampler therefore limits finite-step
extrapolation error and prevents the variance bound in
Eq.~\eqref{eq:probe_variance_bound} from diverging, while the
calibrated noise term compensates for the remaining $(1-\alpha_i)$
isotropic variance.

\paragraph{Learned-field terms.}
Let $\boldsymbol{\delta}=\vect{v}_\theta-\vect{v}$ with Jacobian
$\mat{J}_{\boldsymbol{\delta}}$ and
$\boldsymbol{\delta}_i=\boldsymbol{\delta}(\vect{x}_i,t_i)$.
To isolate the  base proposal error, compare corrected outputs
$\vect{y}_\theta^{+}$ and $\vect{y}^{+}$ from a common input while
holding the history correction, noise amplitude $\nu_i$, and Gaussian
draw $\boldsymbol{\xi}_i$ fixed; changing only the base proposal 
velocity gives $\vect{y}_\theta^{+}-\vect{y}^{+}=h_i\boldsymbol{\delta}_i$,
so Lipschitz continuity of $\varphi$ yields
\begin{equation}
 \bigl|\E[\varphi(\vect{y}_\theta^{+})]-\E[\varphi(\vect{y}^{+})]\bigr|
 \leq h_i\|\nabla\varphi\|_\infty\,\E\|\boldsymbol{\delta}_i\|.
 \label{eq:learned_field_comparison}
\end{equation}
By Proposition~\ref{prop:stochastic_history}, $\hat{\vect{a}}_i$
approximates the learned field's trajectory acceleration $\vect{a}_\theta$,
which differs from the population acceleration by
\begin{equation*}
 \vect{a}_\theta-\vect{a}
 =\partial_t\boldsymbol{\delta}
  +\mat{J}_{\vect{v}}\boldsymbol{\delta}
  +\mat{J}_{\boldsymbol{\delta}}\vect{v}
  +\mat{J}_{\boldsymbol{\delta}}\boldsymbol{\delta}.
\end{equation*}
Because Gaussian integration by parts still holds for $\vect{v}_\theta$,
the unclipped probe along the sampling trajectory satisfies
\begin{equation*}
 \E[\tilde{c}_i]-\frac1D\E[\operatorname{tr}\mat{C}(\vect{x}_i,t_i)]
 =\frac{1-t_i}{Dt_i}\E[
             \operatorname{tr}\mat{J}_{\boldsymbol{\delta}}(\vect{x}_i,t_i)],
\end{equation*}
with clipping adding $\E[\hat{c}_i-\tilde{c}_i]$ to the calibration
bias. Overall, velocity error enters the base proposal, velocity and
derivative errors enter the history drift, and divergence error shifts
the expected noise scale.

\section{Memory representation and implementation conventions}
\label{app:memory_view}
\label{app:variants}
\label{app:implementation}
\paragraph{Non-equilibrium memory.}
Eliminating the moving average gives the exact representation
\begin{equation}
 \vect{x}_{i+1}=\vect{y}_i+
 \sum_{j=0}^{i-1}\frac{\lambda h_i b_i}{2\ell_i}
          \beta^{i-1-j}(\vect{v}_{j+1}-\vect{v}_j)
          +\nu_i\boldsymbol{\xi}_i,\qquad 1\leq i<N-1,
 \label{eq:discrete_memory_dynamics}
\end{equation}
while the final step $i=N-1$ omits the noise term $\nu_i\boldsymbol{\xi}_i$.
Here the drift aggregates past velocity increments with exponentially
decaying weights, whereas the noise scale tracks the response to the
previous perturbation. For $1\leq i<N$, the augmented state
$(\vect{x}_i,\vect{m}_i,\ell_i,\boldsymbol{\xi}_{i-1},\nu_{i-1})$ is
Markovian on the given grid for a one-step base solver (and remains so
for a multistep solver once its solver history is included), whereas
the position process alone is generally non-Markovian.

This coupling of exponentially weighted velocity memory, OU damping
($\alpha_i=\lambda b_i/h_i$), and variance-matched Gaussian noise
provides an analogy to generalized Langevin dynamics
\citep{zwanzig1961memory,mori1965transport}. As the
sampler advances, the refinement center moves with the base proposal
and the corrections adapt to the trajectory, forming a driven,
non-equilibrium update that compensates for the covariance deficit of
coarse numerical integration.

\paragraph{Continuous memory interpretation.}
For a smooth velocity trajectory $\vect{g}(t)$ and relaxation time
$\tau_{\mathrm{m}}>0$, the auxiliary equation
$\dot{\vect{m}}=(\vect{g}-\vect{m})/\tau_{\mathrm{m}}$ has solution
\begin{equation*}
 \vect{m}(t)=\mathrm{e}^{-(t-t_0)/\tau_{\mathrm{m}}}\vect{m}(t_0)
 +\frac1{\tau_{\mathrm{m}}}\int_{t_0}^t
       \mathrm{e}^{-(t-s)/\tau_{\mathrm{m}}}\vect{g}(s)\,\dd s.
\end{equation*}
With $\vect{m}(t_0)=\vect{g}(t_0)$, the residual
$\vect{g}(t)-\vect{m}(t)$ equals the exponentially weighted integral of
$\vect{g}'(s)\,\dd s$; a fixed continuous relaxation time corresponds
to $\beta_i=\mathrm{e}^{-h_i/\tau_{\mathrm{m}}}$, whereas
Algorithm~\ref{alg:sadrift} uses a constant $\beta$ per step.

\paragraph{Time, initialization, and numerical evaluation.}
We use increasing generation time throughout, so models parameterized
by decreasing noise time require the corresponding velocity sign
conversion. At initialization, the history correction is zero and the
covariance scale is the fixed input $\hat{c}_0$; subsequent probes use
$t_i>0$ and $\nu_{i-1}>0$, with the residual computed from the prior
memory before the EMA update in Algorithm~\ref{alg:sadrift}. For small
$\kappa h_i$, evaluating
$b_i=-\operatorname{expm1}(-\kappa h_i)/\kappa$ avoids numerical
cancellation, and the integrated OU perturbation is sampled directly as
$\nu_i\boldsymbol{\xi}_i$ for $0\leq i<N-1$ (and omitted at the final
step $i=N-1$).

\paragraph{Other base solvers.}
In Algorithm~\ref{alg:sadrift}, the base solver constructs its
proposal before OU refinement. Heun2 combines the starting velocity
with a velocity evaluated at its predicted endpoint.
Our SiT-adapted DPM-Solver++~(2M) maintains previous data predictions
for its multistep update. This solver history is distinct from the
velocity EMA used to construct the SADrift correction.
The SADrift memory is updated once per integration interval using
the starting velocity, without additional model evaluations.

The velocity moment identity in Eq.~\eqref{eq:covariance_current} is a
property of linear FM independent of the base solver, and
noise-response calibration holds for any base proposal fixed prior to
the Gaussian draw (since the perturbed state remains conditionally
affine in that draw). By contrast, the leading finite-step covariance
analysis in Theorem~\ref{thm:local_distribution} is specific to Euler
proposals. 
Because second-order proposals, such as Heun2 and DPM-Solver++~(2M),
already incorporate the leading trajectory-acceleration term, adding
$\frac{\alpha_i h_i^2}{2}\hat{\vect{a}}_i$ as $h\to0$ would
over-correct this term and reduce the formal order of accuracy.

Empirically, in the few-step regime (5--20 steps) with classifier-free
guidance, SADrift lowers FID for both Heun2 and DPM-Solver++~(2M)
(Tables~\ref{tab:final_sorted_and_fixed}, \ref{tab:paired_solvers},
and \ref{tab:dpm_sweep}). As the number of steps increases and the step size shrinks, smaller weights become preferable on DPM-Solver++~(2M): the best
weight shifts downward from $\lambda=0.75$ at 5 steps to
$\lambda=0.50$ at 10 and 20 steps, where larger weights
($\lambda\in\{0.70,0.75\}$) degrade both FID and sFID.
Since varying $\lambda$ jointly adjusts the history drift and the
noise scale, this pattern is consistent with over-correction
rather than identifying it as the sole cause.

For higher-order solvers, the history correction can instead be applied
within the predictor stage or attenuated as the step size shrinks,
though such variants lie outside the local covariance analysis of
Theorem~\ref{thm:local_distribution}.

\paragraph{Deterministic limit.}
As $\kappa\to0$ and $\lambda\to1$ with bounded $\hat{c}_i$, we have
$\alpha_i\to1$ and $\nu_i^2\to0$, so the update reduces to
deterministic history extrapolation (with the covariance probe active
only at positive noise levels). In particular, for Euler base proposals
with $\beta=0$, this limit recovers the variable-step two-step
Adams--Bashforth method after its Euler initialization.

\phantomsection
\paragraph{Relation to other inference-time methods.}
\label{app:related_samplers}
Existing inference-time methods improve few-step sampling through
stochastic refinement, variance or covariance estimation, local error
correction, or trajectory history. Restart sampling alternates noise
injection with backward ODE integration \citep{xu2023restart}, Free
Hunch estimates denoiser covariance without extra model evaluations
\citep{rissanen2025freehunch}, and EVODiff builds a variance surrogate
from state and gradient differences to select solver stage
combinations and update magnitudes \citep{li2025evodiff}. For local
error correction, SteinDiff uses Stein's identity to rewrite unknown
clean-signal error terms as observed inner products and divergences
when choosing residual correction magnitudes, which requires extra
vector--Jacobian products \citep{li2026steindiff}. Among
trajectory-history methods, adaptive momentum samplers reuse past
predictions to accelerate diffusion sampling
\citep{wang2023boosting,wen2024score}, while DiFA aligns and fuses
historical predictions across noise levels to form a reference that
refines the current prediction \citep{li2026difa}.

Inspired by DiFA's use of historical predictions as a reference, we
design SADrift to add history-based drift corrections to the sampling
update without extra NFE. In linear FM, we link these corrections to
the leading covariance deficit of coarse Euler steps. In the version
analyzed here, SADrift takes the difference between the current
velocity and the prior exponential moving average of past velocities,
and divides it by the effective time lag to estimate trajectory
acceleration. A local OU transition then combines the resulting
history drift with Gaussian fluctuations: step-size-dependent damping
scales the drift, and the remaining share of the estimated isotropic
covariance deficit sets the noise variance. To calibrate this
variance, SADrift uses the model's response to the previous
perturbation, with the prior velocity memory acting as a control
variate. Similar history-based corrections can also be applied
deterministically or within the predictor and corrector stages of
multistage solvers, whereas our local covariance analysis applies only
to the Euler-based stochastic update above.

\paragraph{Datasets and software resources.}
Table~\ref{tab:datasets_and_codes} lists project links and license
information for all datasets, models, benchmarks, and codebases used.

\begin{table}[!htbp]
\centering
\caption{Datasets, pretrained models, benchmarks, and codebases used.}
\label{tab:datasets_and_codes}
\small
\urlstyle{same}
\setlength{\tabcolsep}{4pt}
\renewcommand{\arraystretch}{1.1}
\begin{tabularx}{\linewidth}{
  @{}
  >{\raggedright\arraybackslash}p{0.19\linewidth}
  >{\raggedright\arraybackslash}X
  >{\raggedright\arraybackslash}p{0.23\linewidth}
  @{}
}
\toprule
\textbf{Name} & \textbf{URL} & \textbf{License} \\
\midrule
SiT
& \url{https://github.com/willisma/SiT}
& MIT License \\
TurboDiffusion
& \url{https://github.com/thu-ml/TurboDiffusion}
& Apache License 2.0 \\
Wan2.1-T2V-1.3B
& \url{https://huggingface.co/Wan-AI/Wan2.1-T2V-1.3B}
& Apache License 2.0 \\
VBench
& \url{https://github.com/Vchitect/VBench}
& Apache License 2.0 \\
ImageNet-$256\times 256$
& \url{https://www.image-net.org/}
& Custom (research only) \\
\bottomrule
\end{tabularx}
\end{table}

\section{Additional experimental results}
\label{app:experiments}

\phantomsection
\paragraph{Evaluation protocol and ablation setup.}
\label{app:evaluated_configuration}
All ImageNet-$256\times 256$ evaluations use a fixed-seed set of 50,000
samples generated from the  pretrained SiT-XL/2 checkpoint~\citep{ma2024sit}
($\mathrm{CFG}=1.5$) and scored against standard ImageNet reference
statistics. In each experiment, baseline and SADrift runs share the same checkpoint, time grid, initial latents, and class labels.  Video evaluations apply
SADrift to the default 4-NFE TurboDiffusion pipeline on Wan2.1-1.3B
under the standard VBench protocol using the same prompts and base settings. All experiments were conducted on a single NVIDIA H200 GPU.

In the 10-step component ablations ($1+\lambda=1.70$, $\beta=0.9$,
$\kappa=1.0$), \emph{without history drift} sets $\vect{r}_i=\zero$
while keeping velocity memory and noise-response calibration;
\emph{without stochastic noise} omits the Gaussian perturbation and
calibration while keeping the deterministic history displacement
$(\alpha_i h_i^2/2)\hat{\vect{a}}_i$; and \emph{base solver} disables
both branches. Effective-lag normalization and noise-response
calibration were not ablated individually here, and both the component and $\beta$ ablations were run separately from
Table~\ref{tab:final_sorted_and_fixed}, so results are compared only
within each table.

\phantomsection
\paragraph{Feature modulation within the history drift.}
\label{app:history_feature_weights}
In our implementation, we apply feature-dependent modulation within
the history-drift branch without additional model evaluations, while
keeping the EMA update and noise-response probe unweighted.
Algorithm~\ref{alg:sadrift} and Theorem~\ref{thm:local_distribution}
present the unweighted formulation, whereas Table~\ref{tab:component_full}
compares the variant with uniform feature weights against the full
configuration; implementation details will be released at
\url{https://github.com/ShiguiLi/SADrift}. 

\paragraph{Fixed-scale solver comparison and DPM-Solver++ sweep.}
Table~\ref{tab:paired_solvers} compares all three base solvers at the
common scale $1+\lambda=1.50$, confirming consistent FID reductions
across 5, 10, and 20 steps, while Table~\ref{tab:dpm_sweep} reports the
full correction-scale sweep for SiT-adapted DPM-Solver++~(2M), showing
that smaller weights become preferable as the step size decreases.

\begin{table}[!htbp]
\centering 
\caption{Few-step sampling on ImageNet $256\times 256$ with pretrained SiT-XL/2 at the fixed scale $1+\lambda=1.50$. DPM-Solver++~(2M) uses the SiT-specific adapter. Baseline and SADrift are compared at the same NFE within each base solver (1 NFE per step for Euler and DPM-Solver++~(2M); 2 per step for Heun2). Relative reductions are computed from unrounded FID values.}
\label{tab:paired_solvers}
\small
\setlength{\tabcolsep}{4pt}
\renewcommand{\arraystretch}{1.1}
\begin{tabular}{lcccc}
\toprule
\textbf{Base solver} & \textbf{Steps} & \textbf{Base FID $\downarrow$} & \textbf{+ SADrift FID $\downarrow$} & \textbf{Reduction} \\
\midrule
Euler & 5 & 52.64 & 25.66 & 51.3\% \\
Euler & 10 & 8.35 & 4.23 & 49.3\% \\
Euler & 20 & 3.33 & 2.46 & 26.1\% \\
Heun2 & 5 & 14.64 & 9.07 & 38.0\% \\
Heun2 & 10 & 3.15 & 2.41 & 23.5\% \\
Heun2 & 20 & 2.20 & 2.04 & 7.3\% \\
DPM-Solver++ (2M) & 5 & 12.31 & 7.38 & 40.0\% \\
DPM-Solver++ (2M) & 10 & 3.57 & 2.73 & 23.3\% \\
DPM-Solver++ (2M) & 20 & 2.46 & 2.15 & 12.7\% \\
\bottomrule
\end{tabular}
\end{table}

\begin{table}[!htbp]
\centering
\caption{Correction-scale sweep with SiT-adapted DPM-Solver++~(2M) on ImageNet $256\times 256$ ($\mathrm{CFG}=1.5$, 50K samples). Gray rows ($1+\lambda=1.00$) denote the base solver; the lowest FID per step budget is highlighted and bold. Each step requires one new model evaluation. } 
\label{tab:dpm_sweep}
\small
\setlength{\tabcolsep}{4pt}
\renewcommand{\arraystretch}{1.1}
\begin{tabular}{cccccccc}
\toprule
\textbf{Steps} & $\boldsymbol{1+\lambda}$ & $\boldsymbol{\lambda}$ & \textbf{IS $\uparrow$} & \textbf{FID $\downarrow$} & \textbf{sFID $\downarrow$} & \textbf{Prec. $\uparrow$} & \textbf{Rec. $\uparrow$} \\
\midrule
\rowcolor{gray!10} 5 & 1.00 & 0.00 & 152.44 & 12.31 & 9.70 & 0.6834 & 0.5073 \\
5 & 1.25 & 0.25 & 167.93 & 9.08 & 6.74 & 0.7244 & 0.5034 \\
5 & 1.50 & 0.50 & 178.67 & 7.38 & 5.93 & 0.7456 & 0.5083 \\
5 & 1.70 & 0.70 & 181.99 & 6.74 & 6.32 & 0.7590 & 0.5107 \\
5 & 1.75 & 0.75 & 182.31 & \cellcolor{bestcell}\textbf{6.65} & 6.52 & 0.7605 & 0.5074 \\
\midrule
\rowcolor{gray!10} 10 & 1.00 & 0.00 & 223.34 & 3.57 & 6.77 & 0.7991 & 0.5657 \\
10 & 1.25 & 0.25 & 231.79 & 2.96 & 5.90 & 0.8094 & 0.5676 \\
10 & 1.50 & 0.50 & 238.16 & \cellcolor{bestcell}\textbf{2.73} & 6.29 & 0.8134 & 0.5695 \\
10 & 1.70 & 0.70 & 240.94 & 2.79 & 7.14 & 0.8146 & 0.5671 \\
10 & 1.75 & 0.75 & 240.91 & 2.84 & 7.41 & 0.8148 & 0.5670 \\
\midrule
\rowcolor{gray!10} 20 & 1.00 & 0.00 & 243.59 & 2.46 & 5.50 & 0.8019 & 0.5904 \\
20 & 1.25 & 0.25 & 250.17 & 2.22 & 5.01 & 0.8065 & 0.5895 \\
20 & 1.50 & 0.50 & 255.11 & \cellcolor{bestcell}\textbf{2.15} & 5.05 & 0.8130 & 0.5892 \\
20 & 1.70 & 0.70 & 258.37 & 2.17 & 5.40 & 0.8145 & 0.5899 \\
20 & 1.75 & 0.75 & 258.96 & 2.19 & 5.52 & 0.8145 & 0.5894 \\
\bottomrule
\end{tabular}
\end{table}

\paragraph{Memory decay and full component ablations.}
Table~\ref{tab:beta_sweep} reports the $\beta$ ablation on 10-NFE
Euler, where metrics vary little across $\beta\in[0.50,0.99]$;
Table~\ref{tab:component_full} presents all five metrics for the
10-step component ablations, including the variant with uniform
feature weights.

\begin{table}[!htbp]
\centering
\caption{Ablation on the EMA decay $\beta$ for 10-NFE Euler (50K samples, fixed seed; default $\beta=0.90$). Run separately from Table~\ref{tab:final_sorted_and_fixed}; values are compared only within this table.}
\label{tab:beta_sweep}
\small
\setlength{\tabcolsep}{4pt}
\renewcommand{\arraystretch}{1.1}
\begin{tabular}{cccccc}
\toprule
$\boldsymbol{\beta}$ & \textbf{IS $\uparrow$} & \textbf{FID $\downarrow$} & \textbf{sFID $\downarrow$} & \textbf{Prec. $\uparrow$} & \textbf{Rec. $\uparrow$} \\
\midrule
0.50 & 188.42 & 6.94 & 9.54 & 0.7418 & 0.5763 \\
0.70 & 188.58 & 6.90 & 9.41 & 0.7429 & 0.5788 \\
0.90 & 188.92 & 6.83 & 9.16 & 0.7435 & 0.5777 \\
0.95 & 189.11 & 6.81 & 9.06 & 0.7442 & 0.5777 \\
0.99 & 189.25 & 6.78 & 8.98 & 0.7444 & 0.5791 \\
\bottomrule
\end{tabular}
\end{table}

\begin{table}[!htbp]
\centering
\caption{Full component ablations at 10 steps ($1+\lambda=1.70$, 50K samples, fixed seed).}
\label{tab:component_full}
\small
\setlength{\tabcolsep}{4pt}
\renewcommand{\arraystretch}{1.1}
\begin{tabular}{lccccc}
\toprule
\textbf{Variant}
& \textbf{IS $\uparrow$}
& \textbf{FID $\downarrow$}
& \textbf{sFID $\downarrow$}
& \textbf{Prec. $\uparrow$}
& \textbf{Rec. $\uparrow$} \\
\midrule
\multicolumn{6}{l}{\textbf{Heun2}} \\
\rowcolor{gray!10}
Base solver & 231.03 & 3.25 & 6.57 & 0.7909 & 0.5818 \\
Without history drift & 230.47 & 3.24 & 6.62 & 0.7898 & 0.5855 \\
Without stochastic noise & 252.24 & 2.23 & 4.75 & 0.8086 & 0.5977 \\
Uniform feature weights & 253.62 & 2.22 & 4.88 & 0.8077 & 0.6013 \\
Full (SADrift) & 249.61 & 2.20 & 4.79 & 0.8087 & 0.5940 \\
\midrule
\multicolumn{6}{l}{\textbf{Euler}} \\
\rowcolor{gray!10}
Base solver & 182.83 & 8.45 & 8.83 & 0.7318 & 0.5293 \\
Without history drift & 183.66 & 8.57 & 8.83 & 0.7289 & 0.5275 \\
Without stochastic noise & 213.65 & 4.72 & 5.69 & 0.7825 & 0.5398 \\
Uniform feature weights & 212.56 & 4.78 & 6.03 & 0.7804 & 0.5373 \\
Full (SADrift) & 215.66 & 4.71 & 5.70 & 0.7837 & 0.5382 \\
\bottomrule
\end{tabular}
\end{table}

\nocite{batifol2025flux,batzolis2021conditional,
  blattmann2023align,chefer2026self,deng2026generative,
  dhariwal2021diffusion,du2024doob,lee2023aligning,
  luo2023latent,peluchetti2023diffusion,podell2024sdxl,
  rombach2022high,sauer2024adversarial,shi2023diffusion,
  sohl2015deep,wallace2024diffusion,xiao2026adapting,
  xiao2026layer,xiao2026staying,xu2023imagereward,
  yin2024one,zheng2023fast,shen2025information,shen2026rnyi}
% \clearpage
% \newpage
% \input{checklist.tex}
\end{document}